\PassOptionsToPackage{table}{xcolor}
\documentclass[11pt, a4paper, onecolumn, logo, nonumbering]{antgroup}
\usepackage[square, numbers, sort&compress]{natbib}
\usepackage{caption}
\usepackage{graphicx}
\usepackage{float}
\usepackage{placeins}
\usepackage{xspace}
\usepackage{pifont}
\usepackage{multirow}

\usepackage{longtable}
\usepackage{hyperref}
\hypersetup{
  hidelinks,
  pdftitle={AoR: Always-on Real-world Environments from Everyday Occupational Workflows}
}
\usepackage{amsfonts}
\usepackage{amsmath}
\usepackage{amssymb}
\usepackage{adjustbox}

\usepackage[bottom]{footmisc}

\usepackage{dsfont}
\usepackage{array}
\usepackage{tabularx}
\usepackage[table]{xcolor}
\usepackage{booktabs}
\usepackage{listings}

\usepackage[most,skins,theorems]{tcolorbox}

\definecolor{customgray}{RGB}{230,230,230}
\definecolor{aorblue}{HTML}{1F4E9C}
\definecolor{tbdred}{HTML}{B42318}
\definecolor{markgreen}{HTML}{2E7D32}
\DeclareRobustCommand{\cmark}{\textcolor{markgreen}{\ding{51}}}
\DeclareRobustCommand{\xmark}{\textcolor{tbdred}{\ding{55}}}

\makeatletter
\newcommand{\TBD}[1]{\textcolor{tbdred}{[TBD\if\relax\detokenize{#1}\relax\else: #1\fi]}}
\newcount\aor@star
\newcommand{\stars}[1]{{\footnotesize\aor@star=0
  \loop\ifnum\aor@star<5 \ifnum\aor@star<#1 \ding{72}\else \ding{73}\fi\advance\aor@star by 1 \repeat}}
\makeatother
\providecommand{\tightlist}{\setlength{\itemsep}{2pt}\setlength{\parskip}{0pt}}

\floatstyle{ruled}
\newfloat{algorithm}{tbp}{loa}
\floatname{algorithm}{Algorithm}

\tcbset{
  aibox/.style={
    width=\linewidth,
    top=8pt,
    bottom=4pt,
    colback=gray!10!white,
    colframe=gray!50!black,
    colbacktitle=gray!70!black,
    enhanced,
    breakable,
    center,
    attach boxed title to top left={yshift=-0.1in,xshift=0.15in},
    boxed title style={boxrule=0pt,colframe=white,},
  }
}
\newtcolorbox{AIbox}[2][]{aibox,title=#2,#1}

\makeatletter
\def\@BTrule[#1]{%
  \ifx\longtable\undefined
    \let\@BTswitch\@BTnormal
  \else\ifx\hline\LT@hline
    \nobreak
    \let\@BTswitch\@BLTrule
  \else
     \let\@BTswitch\@BTnormal
  \fi\fi
  \global\@thisrulewidth=#1\relax
  \ifnum\@thisruleclass=\tw@\vskip\@aboverulesep\else
  \ifnum\@lastruleclass=\z@\vskip\@aboverulesep\else
  \ifnum\@lastruleclass=\@ne\vskip\doublerulesep\fi\fi\fi
  \@BTswitch}
\makeatother

\addto\extrasenglish{
}

 {\begin{list}{}%
         {\setlength{\leftmargin}{#1}}%
         \item[]%
 }
 {\end{list}}
\renewcommand{\today}{}

\title{AoR: Always-on Real-world Environments from \\Everyday Occupational Workflows}

\author{
\textbf{Ant Digital Technologies, Ant Group}
}

\renewcommand{\phi}{\varphi}

\renewcommand{\leq}{\leqslant}
\renewcommand{\geq}{\geqslant}

\renewcommand{\epsilon}{\varepsilon}
\renewcommand{\imath}{\mathrm{i}}

\newlength{\restsubwidth}
\newlength{\restsubheight}
\newlength{\restsubmoreheight}
\newcommand{\rest}[2]{%
        \settowidth{\restsubwidth}{\ensuremath{#2}}
        \settoheight{\restsubheight}{\ensuremath{{}_{#2}}}
        \ensuremath{{#1\hskip 0.5pt}_{\vrule\kern2pt\parbox[b][%
        4pt][b]{\the\restsubwidth}{%
                        \ensuremath{{}_{#2}}}}}
        }

\begin{abstract}
Work agents acquire operational capabilities through interactive environments, yet those grounded in real
workplaces remain scarce. Existing approaches typically hire annotators to record static
demonstrations, handcraft a single simulated company, prompt models to synthesize fictional environments, or
retrieve public files to fit expert-written workflows. All of them construct work environments
outside an operating organization, leaving the work detached from real posts and missing the
business systems, operational records, cross-role handovers and downstream review of active workplaces. Front-line practitioners, however, are the true experts in their own context, and
real organizational work is distributed across daily, environment-dependent practice. We present
AoR (Always-on Real-world Environments), an \emph{Environment First} (Env-first) framework that
turns observed everyday work into executable agent environments in three parts. First, AoR
captures spoken coordination via a wearable badge (AoR-Badge) and software operations via a desktop
probe (AoR-Probe) during ordinary shifts under practitioner control, converting both offline into
de-identified personal workflows. Second, a Work Environment Graph (WEG) links these workflows along
observed cross-role handovers into an organizational model that also scopes reconstruction. Third,
within this scope, AoR rebuilds required software assets into a resettable shared-state simulation
backend (AoR-Sim) and uses a Tri-source Rubric Generator to derive reusable workflow-level criteria from
system constraints, professional standards and accepted or returned deliverables. AoR then binds a
WEG task subgraph and de-identified real case records to AoR-Sim and the workflow criteria, releasing
validated environment instances after executability, scoring and lightweight human-in-the-loop
verification. By reusing workflows, simulated systems and rubric templates across cases, AoR shifts human effort
from per-task authoring to environment construction, so that incoming real cases yield new
environments at scale. We aim to progressively reconstruct real-world work environments across domains from everyday occupational workflows, enabling work agents to explore,
learn continuously and support human practice.
\end{abstract}

\begin{document}
\maketitle

\par\noindent
\begin{minipage}{\textwidth}
\centering
\includegraphics[width=\linewidth]{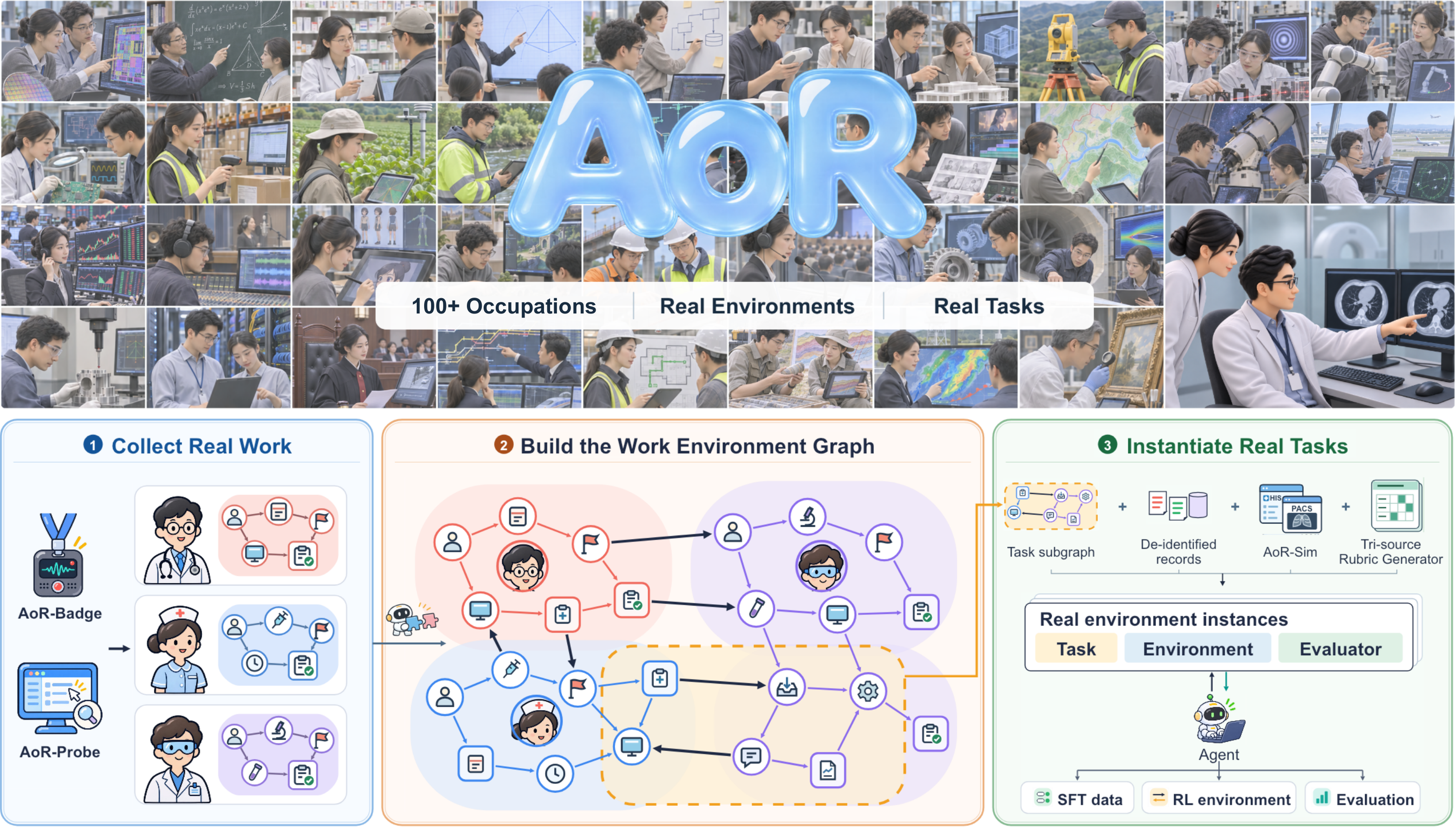}%
\makebox[0pt][r]{\raisebox{.354\linewidth}[0pt][0pt]{\color{aorblue}\footnotemark}\hspace{.579\linewidth}}\par
\captionsetup{skip=5pt}
\captionof{figure}{Overview of AoR. Work in every occupation is a source of agent environments. (1) AoR-Badge and AoR-Probe record real work at each post. (2) Individual workflows are linked through observed handovers into the Work Environment Graph, alongside the rebuilt systems (AoR-Sim) and rubrics from three sources. (3) Task subgraphs and de-identified real records are instantiated into environments for fine-tuning, reinforcement learning and evaluation. The photographs are illustrative.}
\label{fig:overview}
\end{minipage}%
\footnotetext{For reference on occupational categories, see \href{https://www.osta.org.cn/career}{\textcolor{aorblue}{China's national occupational classification (2022 edition)}}.}
\clearpage

\section{Introduction}\label{sec:intro}

Large language models are moving from conversational assistants to work agents expected to carry out professional knowledge work end to end, including operating business software over many steps, maintaining case records, and handing usable deliverables to downstream colleagues~\cite{patwardhan2025gdpval,vidgen2026apex}. Agents acquire these capabilities by interacting with environments that pair tasks with executable tools, data, and evaluative feedback, and recent studies confirm that scaling such environments directly improves agent performance and generalization~\cite{silver2025experience,zhang2026workforge,mehta2026corecraft}. However, current models remain unreliable on long-horizon work, with GPT-6.2 Astra (47.5\%) and Claude Opus 5.5 (43.4\%) leaving more than half of the tasks unsolved in Agents' Last Exam v1.1~\cite{sun2026ale} and full-task completion in OSWorld 2.0 staying below 50\%~\cite{yuan2026osworld2}. Real organizational workflows are even more demanding, as professional decisions must translate into valid state transitions between coupled systems and coordinated cross-role handovers~\cite{xu2024theagentcompany,hayati2026kolab}. A central bottleneck limiting further breakthroughs for such agents is that these training environments remain scarce and far removed from real workplaces. In most professions, business systems, operational records and cross-role coordination reside inside operating organizations and cannot be obtained from the public web, yet live production systems cannot be opened to exploratory agent rollouts because of strict safety, compliance and rollback constraints~\cite{zhou2023webarena,xie2024osworld}. Building interactive learning environments in which both the workplace and the work are real is therefore essential for advancing work agents.

\begin{table}[!t]
\centering
\caption{Comparison of representative existing methods and AoR across eight verifiable criteria and each group's primary limitation. Criterion definitions and paper-level evidence for every mark are provided in Appendix~\ref{app:table1}.}
\label{tab:paradigms}
\footnotesize
\setlength{\tabcolsep}{2pt}\renewcommand{\arraystretch}{1.18}
\newcommand{\grp}[1]{\textbf{#1}}
\newcommand{\hd}[1]{{\scriptsize\color{black!80}\renewcommand{\arraystretch}{0.95}\begin{tabular}[c]{@{}c@{}}#1\end{tabular}}}
\begin{tabularx}{\textwidth}{lcccccccc >{\footnotesize\raggedright\arraybackslash\hyphenpenalty=10000}X}
\toprule
 & \multicolumn{2}{c}{\grp{Environment \& Scale}} & \multicolumn{4}{c}{\grp{Front-line Grounding}} & \multicolumn{2}{c}{\grp{Verification}} & \\
\cmidrule(lr){2-3}\cmidrule(lr){4-7}\cmidrule(lr){8-9}
\textbf{Method} & \hd{Stateful\\systems} & \hd{No per-task\\authoring} & \hd{Rebuilt\\systems} & \hd{Real files\\or records} & \hd{On-duty\\capture} & \hd{Cross-role\\handovers} & \hd{System-state\\checks} & \hd{Deliverable\\rubrics} & \textbf{Primary limitation} \\
\midrule
OpenCUA~\cite{wang2025opencua} & --- & \xmark & --- & --- & \xmark & --- & --- & --- & \begin{tabular}[c]{@{}l@{}}Static traces only,\\human-labor scaling\end{tabular} \\
\arrayrulecolor{black!18}\midrule[0.4pt]\arrayrulecolor{black}
CoreCraft~\cite{mehta2026corecraft} & \cmark & \xmark & \xmark & \xmark & \xmark & \xmark & \xmark & \cmark & \begin{tabular}[c]{@{}l@{}}One fictional company,\\per-task authoring\end{tabular} \\
\arrayrulecolor{black!18}\midrule[0.4pt]\arrayrulecolor{black}
EnvScaler~\cite{song2026envscaler} & \cmark & \cmark & \xmark & \xmark & \xmark & \xmark & \cmark & \xmark & \multirow{3}{=}{\raggedright Synthetic systems, no rubrics or handovers} \\
AWM~\cite{wang2026awm} & \cmark & \cmark & \xmark & \xmark & \xmark & \xmark & \cmark & \xmark & \\
AgentMercury~\cite{jeong2026agentmercury} & \cmark & \cmark & \xmark & \xmark & \xmark & \xmark & \cmark & \xmark & \\
\arrayrulecolor{black!18}\midrule[0.4pt]\arrayrulecolor{black}
WorkForge~\cite{zhang2026workforge} & \xmark & \cmark & \xmark & \cmark & \xmark & \xmark & \xmark & \cmark & \multirow{3}{=}{\raggedright Public files, no stateful systems or handovers} \\
GraphForge~\cite{su2026graphforge} & \xmark & \cmark & \xmark & \cmark & \xmark & \xmark & \xmark & \cmark & \\
Agent-R\textsuperscript{2}~\cite{pan2026agentr2} & \xmark & \cmark & \xmark & \cmark & \xmark & \xmark & \xmark & \cmark & \\
\midrule
\rowcolor{aorblue!8}
\textbf{AoR (ours)} & \cmark & \cmark & \cmark & \cmark & \cmark & \cmark & \cmark & \cmark & --- \\
\bottomrule
\end{tabularx}
\par\smallskip
{\scriptsize\color{black!65}\raggedright\noindent \cmark\ present \quad \xmark\ absent \quad --- not applicable\par}
\end{table}

Existing approaches to building work-agent environments exhibit three fundamental limitations, as summarized in Table~\ref{tab:paradigms}. First, most routes face a sharp trade-off between interactive business environments and scalability. Human demonstrations such as OpenCUA, where over 600 annotators spent six months recording 22.6K desktop tasks~\cite{wang2025opencua}, produce static traces without an interactive backend and scale linearly with human labor. Handcrafted simulations such as CoreCraft~\cite{mehta2026corecraft} offer a stateful tool backend, yet remain confined to one fictional company with over 2,500 manually authored entities and per-task expert design. Second, scalable approaches remain detached from real front-line practice, as model-written simulators such as EnvScaler, AWM and AgentMercury~\cite{song2026envscaler,wang2026awm,jeong2026agentmercury} automate stateful backends and task generation by synthesizing fictional software and states rather than rebuilding real business systems. Public-file pipelines such as WorkForge, GraphForge and Agent-R\textsuperscript{2}~\cite{zhang2026workforge,su2026graphforge,pan2026agentr2} improve workspace richness, yielding 5.4 times as many files and 2.4 times as many types as model synthesis in WorkForge, yet offer only stateless file workspaces without interactive business software, operational records, workflow rules or front-line context. Third, existing pipelines reduce organizational work to isolated single-role tasks within a single workspace, and even when GraphForge builds a task dependency graph~\cite{su2026graphforge}, it links public documents rather than collaborating staff, omitting real cross-role handovers, revision loops and downstream review. Without real system rules and colleague acceptance, automated verification also remains one-sided, either validating synthetic backend states without deliverable rubrics~\cite{song2026envscaler,wang2026awm,jeong2026agentmercury} or grading file outputs, even with file-level checks, without real system-state validation and downstream review criteria~\cite{zhang2026workforge,su2026graphforge,pan2026agentr2}.

Fundamentally, prior approaches face these limitations because they construct work environments outside an operating organization. Instead, we ground environment construction inside operating workplaces through three core claims. We adopt an \emph{Environment First} (Env-first) approach, shifting modeling from isolated tasks that cannot be enumerated in advance to shared stateful environments capable of supporting diverse work continuously. Equally important, \emph{front-line practitioners are the true experts in their own context}, so the tasks, workflows, software interactions and operational records of these environments should come directly from staff on duty, whose daily work naturally reflects real decision conditions and on-the-spot adjustments. At the same time, \emph{real organizational work is distributed across human experiences}, unfolding across collaborating roles and cross-role handovers that no single post can capture alone. Together, these claims define our construction route, which captures everyday front-line work and rebuilds underlying business systems and verification checks into resettable interactive environments.

To realize this route, inspired by distributed in-situ collection in embodied AI such as AoE~\cite{yang2026aoe} and leveraging the badges and desktops already at workplace posts, we present AoR (Always-on Real-world Environments), an Env-first framework that constructs executable agent environments from observed everyday work in three parts, as illustrated in Figure~\ref{fig:overview} and detailed in Section~\ref{sec:system}. First, during \emph{always-on collection}, a wearable staff badge (AoR-Badge) records spoken coordination across task assignments, exception handling and handovers, while a lightweight desktop probe (AoR-Probe) records operations in business software during ordinary shifts under practitioner control, with no script or repeated demonstration. An offline processing pipeline then converts both synchronized streams through de-identification and cross-modal alignment into structured personal workflows. Second, by building a \emph{Work Environment Graph} (WEG), we link these distributed personal workflows along observed cross-role handovers into a unified organizational model capturing activity dependencies, inputs, outputs and exception branches. Beyond workflow modeling, the WEG scopes subsequent reconstruction without blindly cloning massive production systems, defining which subgraphs and handovers form task boundaries, which software functions and state rules the simulation backend must rebuild, and which deliverables and return nodes anchor evaluation. Third, within the WEG-defined scope, we rebuild the organization's required software assets from interfaces, schemas, permissions and observed interaction records into an isolated, resettable simulation backend over a single shared state engine (AoR-Sim), exposed through a unified interaction layer of role-scoped system tools. In parallel, a Tri-source Rubric Generator distills workflow-level criteria from system constraints, professional standards and accepted or returned deliverables, reviewed once by front-line experts for cross-case reuse alongside deterministic state checks and deliverable grading. Binding de-identified real cases to matching WEG task subgraphs, AoR-Sim initial states and instantiated criteria, followed by executability, scoring and lightweight human-in-the-loop verification, produces validated environment instances at scale for fine-tuning, reinforcement learning and evaluation without per-case expert authoring.

We instantiate AoR end to end in a real hospital. Using AoR-Sim's shared state engine, we reconstruct coupled hospital systems that support diverse functional roles across multiple departments. This deployment yields 872 real-world medical environments and a case-grouped held-out benchmark of complex medical tasks (\texttt{AoR-MedEval}). On this held-out benchmark, supervised fine-tuning on AoR trajectories raises the overall score of Qwen3.6-27B~\cite{qwen2026qwen36} from 51.43 to 64.21 (+12.78) and lifts end-to-end task success from 10.53\% to 57.89\% by reducing multi-step state violations and incomplete deliveries. Because training and evaluation are strictly separated by patient case group, this generalization to unseen cases validates grounding linked system states and evaluation criteria in real workplace workflows, while the same resettable environments directly support subsequent online reinforcement learning.

Our main contributions are summarized as follows.

\begin{itemize}
\tightlist
\item
  We advance an \emph{Environment First} (Env-first) paradigm grounded in operating workplaces around three core claims (environment-centric modeling, front-line practitioner expertise and distributed cross-role work), turning everyday work into a continuing source of resettable interactive environments for agent training and evaluation.
\item
  We design and implement the AoR system, integrating dual-channel always-on collection (AoR-Badge and AoR-Probe), cross-role Work Environment Graph modeling to capture workflows and scope reconstruction, shared-state simulation in AoR-Sim, and workflow-level evaluation via the Tri-source Rubric Generator, shifting human effort from per-task authoring to reusable system and workflow construction.
\item
  We instantiate AoR end to end in a real hospital to build 872 real-world medical environments and a case-grouped held-out benchmark (\texttt{AoR-MedEval}), showing that supervised fine-tuning on AoR trajectories raises the overall score of Qwen3.6-27B from 51.43 to 64.21 (+12.78) and end-to-end task success from 10.53\% to 57.89\% on unseen high-difficulty medical cases.
\end{itemize}

\section{Related Work}\label{sec:related}

Table~\ref{tab:paradigms} contrasted representative existing methods with AoR across the three
fundamental limitations of prior work. Here we review the broader literature along the three core
ingredients required to train and evaluate a work agent: the interactive environment itself, the
tasks posed within it, and the rubrics used to verify execution.

\subsection{Environments for Work Agents}\label{sec:related-envs}

An agent environment supplies the systems an agent acts on and the data those systems hold, and
prior work obtains the two in three ways. Where the workplace is public, it can be packaged
directly: software engineering environments are built from open-source repositories and their test
suites, growing from the 2,438 task instances of SWE-Gym to the 45,320 and 807,693 executable
environments of daVinci-Env and SWE-Universe~\cite{pan2024swegym,fu2026davincienv,chen2026sweuniverse},
and terminal environments are assembled similarly from Dockerized repositories and existing
sources~\cite{wu2026terminaltraj,shen2026seta}. Where no public workplace exists, the environment
has to be written. Enterprise simulations and interactive benchmarks such as WebArena, OSWorld,
WorkArena, TheAgentCompany and CoreCraft are built by hand, which suits evaluation on a compact set
of environments or models a single invented company, but does not scale training supply across real
organizations~\cite{zhou2023webarena,xie2024osworld,drouin2024workarena,xu2024theagentcompany,mehta2026corecraft}.
To automate synthesis, AgentScaler simulates environments behind collected tool
APIs~\cite{fang2025agentscaler}, EnvScaler and Agent World Model have a model write tool backends
and populate their state~\cite{song2026envscaler,wang2026awm}, AgentMercury expands a business
scenario into a multi-service company with seeded state~\cite{jeong2026agentmercury}, Agent-World
draws on existing databases and tool ecosystems~\cite{dong2026agentworld}, and CUA-Gym and MAI-Gym
generate mock applications for computer-use agents, the latter including resettable clones of seven
consumer apps built with the real app as reference~\cite{wang2026cuagym,tong2026maigym}. A third
group keeps general-purpose tools and makes the file data real: WorkForge, GraphForge,
Agent-R\textsuperscript{2} and NexForge populate a workspace with files retrieved from public
sources~\cite{zhang2026workforge,su2026graphforge,pan2026agentr2,zhao2026nexforge}, and Cowork-Gym
adds a simulated user editing the shared workspace~\cite{zou2026coworkgym}. Across these lines of
work, the systems are either generic workspace tools or synthetic inventions, and the data are
either public or model-generated. AoR-Sim instead rebuilds the actual business systems operated by
an organization, together with their role permissions and state rules, and loads them with
de-identified records of real cases.

\subsection{Task Generation}\label{sec:related-tasks}

Once an environment exists, tasks must be posed in it, and prior work typically uses a model to
generate them from one of several starting points~\cite{huang2025envscaling}. Exploration-based
methods let an agent interact with an existing environment and derive tasks and trajectories from
its rollouts~\cite{su2025learnbyinteract,sun2024osgenesis,xu2024agenttrek,zhou2025selfchallenging},
while mutation-based methods such as SWE-smith and R2E-Gym create software tasks by breaking tests
or back-translating commits~\cite{yang2025swesmith,jain2025r2egym}. State-based methods have a model
inspect the initial state of a synthesized environment and write solvable tasks, as in EnvScaler and
AgentMercury~\cite{song2026envscaler,jeong2026agentmercury}. Description-based methods start from an
external account of work: expert workflow blueprints in WorkForge, occupational seeds in GraphForge
and Agent-R\textsuperscript{2}, and capability requirements in
NexForge~\cite{zhang2026workforge,su2026graphforge,pan2026agentr2,zhao2026nexforge}; TerminalHorizon
extends tasks in stages under one goal~\cite{zou2026terminalhorizon}, and FACET and Anchor maintain
consistency across instruction, environment, solution and verifier from a shared state or
specification~\cite{shi2026facet,rana2026anchor}. A smaller body of work records people at
computers: OpenCUA collects demonstrations from recruited annotators who devise tasks across roughly
200 applications~\cite{wang2025opencua}, while commercial efforts such as RealCUA and OOAK record
unscripted desktop activity or license archived company histories~\cite{fig2026realcua,ooak2026}. By
their public descriptions, these efforts yield static screen trajectories or archived record copies
rather than resettable organizational systems coupled with cross-role handovers and executable
evaluators. In AoR, no task is scripted by a model or an external author: each task is a subgraph of
the WEG observed at real posts, together with its upstream and downstream handovers, bound to a
matching real case. While the WEG relates to process mining over event and UI
logs~\cite{vanderaalst2016process,leno2021rpm}, process mining targets workflow analytics whereas AoR
fuses spoken coordination and cross-role handovers to compile observed work directly into runnable
agent environments.

\subsection{Rubric Generation}\label{sec:related-eval}

Training and evaluating work agents also require criteria that judge whether a task was completed
acceptably, and prior work obtains them in three ways. First, domain experts author rubrics task by
task, as in GDPval, APEX-Agents and
CoreCraft~\cite{patwardhan2025gdpval,vidgen2026apex,mehta2026corecraft}, providing reliable grading
at a human cost that scales linearly with task count. Second, experts specify a criteria framework
once and a model instantiates query-level rubrics linked to those dimensions, as in
APTER~\cite{wang2026apter}. Third, a model synthesizes checks directly from the environment, such as
state-validation functions in EnvScaler and Agent World Model~\cite{song2026envscaler,wang2026awm},
programmatic and semantic verifiers extracted from workspace facts in
WorkForge~\cite{zhang2026workforge}, or evidence-graph rubrics in
GraphForge~\cite{su2026graphforge}. Such model-derived checks align with their synthetic workspace,
yet receive limited calibration from practitioners who actually accept the work in
practice. As detailed in Section~\ref{sec:criteria}, AoR instead fuses
three signals natively co-located in an operating workplace: deterministic system constraints from
AoR-Sim, expert-reviewed workflow frameworks in the spirit of APTER, and positive and negative
deliverable exemplars from real cross-role handovers, where accepted versions and returned drafts
with spoken return rationales ground grading in actual workplace acceptance, reviewed once per
workflow and reused across incoming cases.

\section{Always-on Real-world Environment System}\label{sec:system}

\subsection{Overview}\label{sec:overview}

Guided by our Env-first paradigm, AoR turns multi-role workplaces observed in daily operation into
resettable interactive environments by capturing spoken coordination and software operations on duty
and rebuilding the underlying business systems. Converting an operating workplace into executable
agent environments requires solving three coupled challenges, namely capturing authentic multi-role
workflows without staging, scoping and safely rebuilding the necessary business systems outside
production, and verifying both operational states and deliverable quality. Grounded in the premises
that front-line staff are the real experts on their own posts and that organizational workflows
unfold across cross-role handovers, AoR observes ordinary shifts directly rather than writing
isolated task scripts or staging demonstrations. Structurally, AoR realizes its three core parts across five coordinated stages, namely (1) always-on
dual-channel collection and offline processing, (2) Work Environment Graph (WEG) modeling that
captures cross-role workflows and scopes reconstruction, and (3) three WEG-scoped downstream stages
covering AoR-Sim construction, Tri-source Rubric Generator synthesis and case-level environment
instantiation.

\begin{figure}[!t]
\centering
\includegraphics[width=\textwidth]{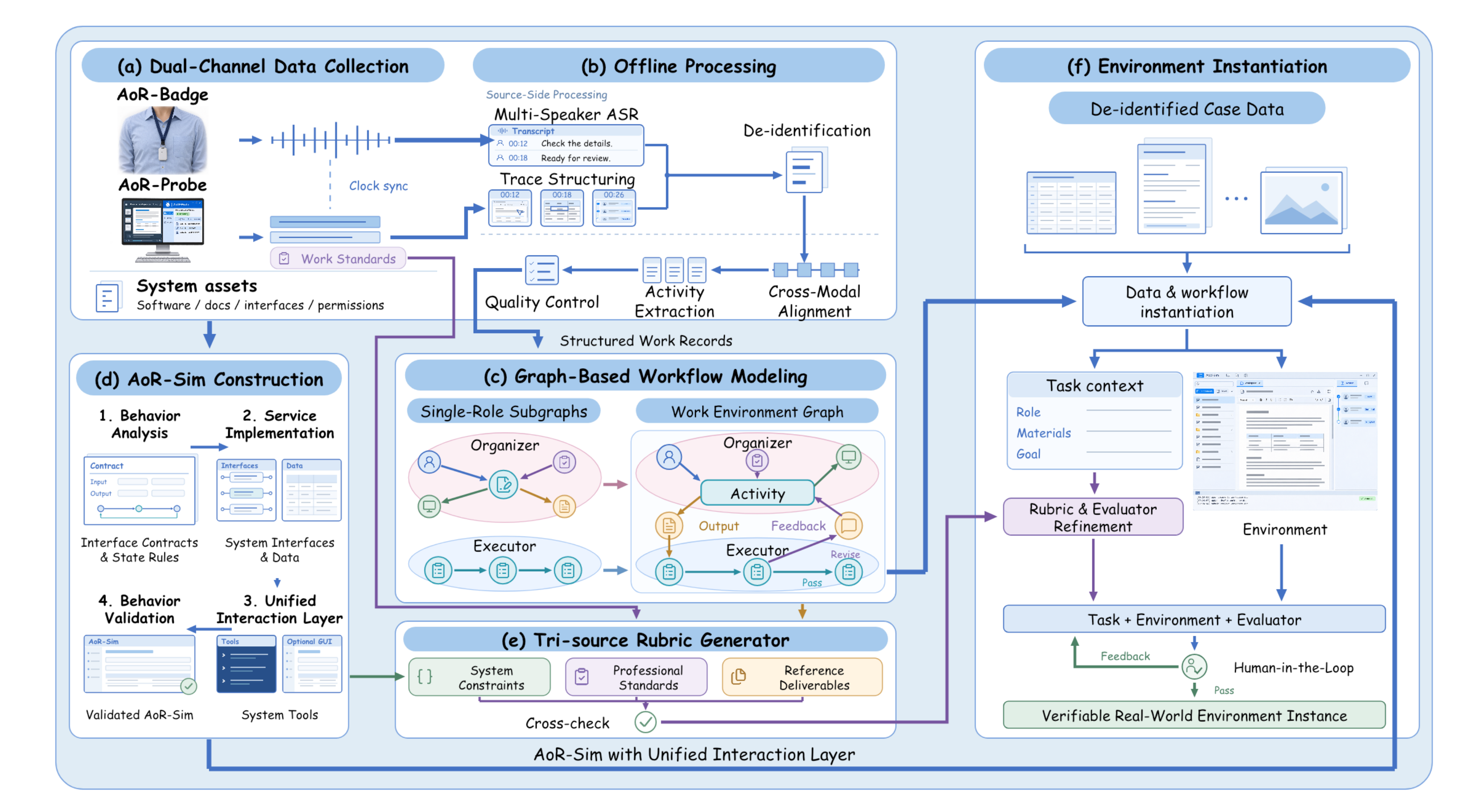}
\caption{The AoR end-to-end pipeline. (a) Dual-channel data collection. (b) Offline processing. (c) Graph-based workflow modeling. (d) AoR-Sim construction. (e) Tri-source Rubric Generator. (f) Environment instantiation. While static asset analysis in (d) can proceed alongside workflow modeling in (c), the Work Environment Graph (WEG) constructed in (c) defines the functional and state-transition scope that guides AoR-Sim reconstruction in (d) as well as evaluation anchors in (e) and task boundaries in (f).}
\label{fig:pipeline}
\end{figure}

Figure~\ref{fig:pipeline} traces this end-to-end pipeline from live workplace observation to
executable environment delivery across panels (a) to (f). Section~\ref{sec:collection} details
always-on collection, where AoR-Badge and AoR-Probe capture raw workplace speech and desktop streams
in (a) before offline processing in (b) converts them into de-identified, structured work records.
Section~\ref{sec:weg} describes graph-based workflow modeling in (c), which abstracts these records
into single-role subgraphs, links them along observed handovers into the global Work Environment
Graph (WEG), and scopes the software functions, state transitions and deliverable nodes needed
downstream. Guided by this scope, Section~\ref{sec:sim} presents AoR-Sim construction in (d), which
rebuilds the required business systems from organizational software assets and observed interaction
records. Building on both outputs, Section~\ref{sec:criteria} introduces the Tri-source Rubric
Generator in (e), combining system rules from AoR-Sim, domain standards from organizational assets
and accepted or returned deliverables from the WEG to attach reusable evaluation criteria to the
graph. Finally, Section~\ref{sec:instantiation} covers environment instantiation in (f), which binds
a target WEG subgraph and its criteria to AoR-Sim and a matched real case, releasing validated
environment instances composed of a task, a resettable environment and an automated evaluator.

\subsection{Dual-Channel Collection and Offline Processing}\label{sec:collection}

In real workplaces, formal edits and submissions take place in business software, whereas task
assignments, decision rationales and handover remarks frequently occur in speech. Recording only
desktop operations loses the intent and collaborative context behind actions, whereas recording only
speech misses concrete software operations and state changes. AoR therefore captures synchronized
speech and desktop interactions during routine work and restructures both streams offline into
structured work records indexed by task and step.

\subsubsection{Always-on dual-channel collection}\label{sec:dual-channel}

\textbf{Speech channel.} AoR-Badge records timestamped speech during ordinary shifts, capturing task
assignments, review opinions, handover feedback and spoken remarks. These spoken signals preserve
the reasons behind an operation and the causes of exceptions that software records never capture,
providing the primary semantic basis for task attribution and workflow reconstruction.

\textbf{Desktop channel.} AoR-Probe is a lightweight desktop probe running alongside authorized
business applications that captures UI interactions, application events and key-frame screenshots on
a unified timeline. Capture is restricted to authorized applications and remains under practitioner
control, with all recordings de-identified at the source before export. Practitioners write no task scripts and only add lightweight task marks (such as task boundaries,
key steps or handover notes) to captured events during routine work.

\textbf{Parallel organizational assets.} Alongside live collection, the participating organization
provides available static system and domain assets, including software documentation, interface
specifications, data schemas, permission configurations, professional standards and business
templates. Within the scope identified by the WEG, these assets seed AoR-Sim reconstruction and
rubric design, while undocumented interface and state behaviors are recovered from observed
interaction records during simulation construction.

\textbf{Synchronization and collection control.} Clock calibration, unified timestamps and shared
task marks align the speech and desktop streams in time. Throughout the shift, staff can pause or
resume recording at any moment, with timestamps explicitly marking the intervals between recorded
segments.

\subsubsection{Offline processing and quality control}\label{sec:offline}

An offline pipeline converts raw recordings into de-identified, step-aligned work activities across
six sequential stages.

\textbf{Speech transcription.} Timestamped automatic speech recognition (ASR) and speaker
diarization map each utterance to a functional role via registration records or manual confirmation.
The stage separates procedural domain know-how from task execution records and distinguishes stated
plans or suggestions from completed actions. Meaning-altering recognition errors are corrected at
the source against desktop context, consulting on-site staff only when ambiguity persists.

\textbf{Desktop trace structuring.} Raw UI interactions, application events and key-frame
screenshots are ordered chronologically by task, merging low-level clicks and consecutive field
edits, deduplicating screenshots and filtering system noise. Optical character recognition (OCR)
extracts window titles, field labels and status messages bound to interface controls to form
structured events with target objects, timestamps and system feedback, re-linking interrupted
sessions while retaining retries, revisions and rework as genuine operational signals.

\textbf{Data de-identification.} Before export, the pipeline excludes out-of-scope records and any
inadvertently captured non-consented speech, and masks or replaces identifying information across
transcripts, operation fields, screenshots and file metadata. Tracked business objects receive consistent surrogate identifiers to preserve temporal,
version and material links. Only verified de-identified records and required screenshots are
exported, while raw recordings and identity mappings remain isolated under source access control.

\textbf{Cross-modal alignment.} Because timestamps alone fail when staff interleave cases, spoken
mentions and intents are anchored to window titles, surrogate identifiers, task marks and button
feedback, pairing spoken instructions with software submissions only when semantics, object and
feedback agree. Shared surrogate identifiers and pre- and post-operation states stitch interleaved
cases together (while speech-free tasks follow operation order and interface context), cleanly
separating execution intent, attempted action and completed outcome.

\textbf{Activity extraction.} Aligned transcripts, operation sequences and state changes sharing a
local goal are grouped into structured work activities recording functional role, target object,
inputs, outputs and result evidence across software steps, communication and handovers. Boundaries
follow task marks, material updates and business-state transitions while preserving interruption,
retry and rework links along with pointers to de-identified evidence.

\textbf{Quality control.} Final inspection verifies scope, task attribution, activity boundaries,
chronological order and cross-source agreement across objects, versions and states. Unclear
transcripts or links are reprocessed locally, whereas cases needing raw audio, unmasked screens or
domain clarification return to the source for review and de-identification re-verification. Remaining
unresolved fields receive an explicit ``unknown'' marker, and validated outputs form the structured
work records fed into workflow modeling.

\subsection{Graph-Based Workflow Modeling}\label{sec:weg}

Workplace execution weaves fine-grained individual operations together with structured cross-post
handovers. Representing an entire organization as a flat flowchart blurs role boundaries and drops
the semantics of collaboration and review. As shown in Figure~\ref{fig:pipeline}(c), AoR instead
combines structured work records with the procedural domain know-how extracted during transcription
to construct a two-level Work Environment Graph (WEG). Local execution within each role is first
modeled as a single-role subgraph, after which observed handovers couple these subgraphs into an
organization-wide graph. Because roles are defined by business function rather than administrative
job title, one practitioner may act in different roles across tasks. Beyond unifying actors,
activity goals, software operations, business artifacts and quality standards within one structure,
the WEG directly defines the scope for downstream simulation reconstruction and evaluation design.

\subsubsection{Single-role subgraphs}\label{sec:single-role}

Let \(\mathcal{R}\) denote the set of functional roles in an organization. For each role
\(r \in \mathcal{R}\), structured work records are aggregated by task and business object into a
directed attributed subgraph \(\mathcal{G}_r = (\mathcal{V}_r, \mathcal{E}_r)\). Each node
\(v \in \mathcal{V}_r\) represents a work activity performed by role \(r\):
\[v = (g, \mathcal{F}, \mathcal{I}, \mathcal{O}, \mathcal{M}),\]
where \(g\) is the activity goal (e.g., assigning a review or submitting an approval request),
\(\mathcal{F}\) is the set of invoked software functions across business systems (empty for pure
communication), \(\mathcal{I}\) and \(\mathcal{O}\) denote input and output artifacts (files,
records, review opinions, queue items and business states), and \(\mathcal{M}\) stores pointers to
supporting evidence (de-identified transcripts, interaction records, screenshots and practitioner
confirmations, with raw audio kept at the source). In a report-review activity, for instance,
\(\mathcal{I}\) holds the draft report and supporting records, \(\mathcal{O}\) captures the review
opinion and updated report status, and \(\mathcal{M}\) links the interaction records of inspecting
materials, editing fields and submitting the decision.

Directed edges \(\mathcal{E}_r\) capture intra-role execution dependencies, artifact flow and local
rework loops:
\[e = (u, v, k, c), \quad u, v \in \mathcal{V}_r, \quad k \in \mathcal{K}_{\mathrm{in}},\]
where \(\mathcal{K}_{\mathrm{in}}\) is the set of intra-role relation types and \(c\) is the
transition guard (empty when unconditional). Edges are induced from task marks,
input-output matching and state transitions, with ordering verified against timestamps.

Across recurring instances of the same task family, AoR normalizes and merges activity nodes by
matching invoked software function signatures, input-output object types and action semantics to
induce the workflow backbone. Rather than discarding deviations, AoR preserves conditional branches,
workarounds and exception paths observed in practice alongside the backbone, distilling each branch
condition \(c\) from spoken explanations of exceptions paired with observed state changes. Both
backbone nodes and branch edges retain pointers to their source instance traces so every abstract
graph element remains traceable to real work records.

\subsubsection{Cross-role Work Environment Graph}\label{sec:cross-role}

AoR couples the single-role subgraphs \(\{\mathcal{G}_r\}_{r \in \mathcal{R}}\) through observed
cross-role handover edges into the global Work Environment Graph:
\[\mathcal{G} = (\mathcal{V}, \mathcal{E}), \quad \mathcal{V} = \bigcup_{r \in \mathcal{R}} \mathcal{V}_r, \quad \mathcal{E} = \Bigl(\bigcup_{r \in \mathcal{R}} \mathcal{E}_r\Bigr) \cup \mathcal{E}_{\mathrm{cross}}.\]
Each handover edge \(e = (u, v, k, c) \in \mathcal{E}_{\mathrm{cross}}\) links activities across
distinct roles, \(u \in \mathcal{V}_{r_i}\) and \(v \in \mathcal{V}_{r_j}\) (\(r_i \neq r_j\)),
under collaboration type \(k \in \mathcal{K}_{\mathrm{cross}}\). Organizational know-how defines
responsibility boundaries and delivery norms, while structured work records provide instance-level
proof of delivery and receipt. Verified instance handovers are then lifted onto canonical activity
nodes with condition-dependent variations represented as explicit branches. An organizer dispatching a
re-check and a reviewer executing it, for example, reside in separate role subgraphs connected by a
task-assignment edge.

The cross-role edge set \(\mathcal{E}_{\mathrm{cross}}\) models asynchronous receipt, queue-based
dispatch and batch handovers, while \(\mathcal{K}_{\mathrm{cross}}\) encodes collaboration
semantics including assignment, submission, return for revision and post-revision confirmation.
Two-way review loops are represented explicitly, such as a first-line practitioner submitting a
draft and receiving it back for rework. Because one deliverable may feed multiple downstream posts
and one activity may await several upstream inputs, \(\mathcal{G}\) naturally captures branching,
parallelism and synchronization across an organization. Attaching applicable professional standards
and delivery rules to activity nodes and output sets \(\mathcal{O}\) completes a unified model of
who performs each step, how artifacts move across posts and what standards deliverables must meet.

\textbf{Scoping downstream reconstruction.} Beyond representing organizational workflows,
\(\mathcal{G}\) provides a grounded scope for all subsequent stages without cloning entire
production systems. First, target task subgraphs \(\mathcal{G}_{\mathrm{task}} \subset \mathcal{G}\)
together with their incident upstream and downstream handover edges in
\(\mathcal{E}_{\mathrm{cross}}\) define task boundaries, prerequisites and delivery endpoints.
Second, the invoked software functions \(\mathcal{F}\) aggregated across nodes \(v \in \mathcal{V}\)
and the shared state changes linking input artifacts \(\mathcal{I}\), output artifacts \(\mathcal{O}\)
and handover queues identify which system interfaces and state-transition rules AoR-Sim must
rebuild, leaving unrelated production modules outside the simulation scope. Third, the output sets
\(\mathcal{O}\) and return-for-revision edges in \(\mathcal{E}_{\mathrm{cross}}\) specify which
deliverables and review loops anchor evaluation criteria synthesis.

\subsection{AoR-Sim Construction}\label{sec:sim}

Active production systems cannot be opened to exploratory agent rollouts because security and
compliance boundaries prohibit live mutations while these systems lack state resets, parallel
execution and uniform agent interfaces. AoR-Sim addresses this by rebuilding an organization's
required business functions and state rules into an isolated, resettable simulation backend that is
constructed once per scoped system suite and reused across workflows and incoming cases. Although
initial analysis of static software assets can proceed alongside WEG modeling, functional coverage
and state boundaries follow the WEG across four construction steps, as shown in
Figure~\ref{fig:pipeline}(d).

\textbf{Behavior analysis.} Within the WEG-defined scope, AoR jointly analyzes software
documentation, interface specifications, data schemas, permission configurations and observed
interaction records to recover core business objects, operation interfaces, parameter constraints,
role permissions and state-transition rules. The resulting interface contracts define inputs,
outputs and exception semantics, while state rules specify preconditions and cross-role side
effects, such as a draft submission updating item status and enqueueing a pending review task.

\textbf{Service implementation.} An isolated backend implements these contracts across querying,
editing, submitting and reviewing over a single shared state engine that enforces data-version
locking, role-permission isolation and cross-step queue coupling. Every call verifies role
preconditions before atomically committing state, version and queue updates so that earlier actions
constrain later steps as in production, while built-in snapshot and reset primitives support
deterministic state restoration across parallel rollouts.

\textbf{Unified interaction layer.} Over this shared backend, AoR-Sim wraps rebuilt services and
state operations into standardized, role-scoped system tools with schema validation, structured
returns and parseable error diagnostics. Because every tool operates on the same state engine, permissions and transition rules remain
consistent across all exposed endpoints, and graphical user interfaces can also be mounted over the
same engine whenever visual interaction is required.

\textbf{Behavior validation.} Before releasing the simulation backend for rubric synthesis and
instantiation, AoR validates it offline by replaying representative historical operation sequences
from de-identified cases against initial snapshots to confirm response fidelity, permission
enforcement, cross-system queue updates and deterministic snapshot-and-reset recovery across
parallel rollouts (Section~\ref{sec:exp-sim}).

\subsection{Tri-source Rubric Generator}\label{sec:criteria}

Evaluating professional work requires more than matching a final state or fixed reference
trajectory, because acceptable execution must preserve legal system states, follow domain standards
and deliver substantive professional quality. Anchored to the output sets \(\mathcal{O}\) and
return-for-revision edges in the WEG, the Tri-source Rubric Generator distills evaluation criteria
from three complementary workplace sources: (1) system constraints from AoR-Sim interface
contracts, role permissions and state-transition rules, (2) professional standards from
organizational domain guidelines and post requirements, and (3) reference deliverables from
accepted outputs and WEG review cycles. In particular, contrasting returned drafts against
subsequently accepted revisions alongside the spoken rationales recorded when downstream colleagues
returned them surfaces tacit quality defects that written manuals omit. Front-line practitioners
cross-check these three sources once per workflow rather than per task, binding approved criteria,
reference exemplars and checking rules directly to WEG activity nodes and output sets
\(\mathcal{O}\) to amortize human review across all later cases.

At evaluation time, the automated evaluator combines deterministic programmatic checks over
execution traces and final AoR-Sim states with multimodal or LLM-based rubric grading of submitted
deliverables against reference exemplars and domain standards. Paired with the complete execution
trace, this hybrid evaluator verifies both process legality and substantive content quality while
scoring overall delivery and attributing each failure to either system-state violations or flawed
domain reasoning.

\subsection{Environment Instantiation}\label{sec:instantiation}

Environment instantiation couples the WEG, AoR-Sim and workflow-level criteria into executable
instances as new real cases arrive. AoR first selects a task subgraph with a clear goal from
\(\mathcal{G}\) and matches it with real business cases whose de-identified object and version
histories satisfy its input and output dependencies. When instantiating a local stage of a
cross-role workflow, such as second-line review, AoR traces upstream handover edges to restore
prerequisite artifacts, queue entries and historical records right before the target activity
begins, while stripping all subsequent revisions, review remarks and final outcomes to prevent
future information leakage. Configuring role permissions, the unified interaction layer and a
resettable initial snapshot then yields a runnable environment instance.

Next, AoR maps and replays the accepted operations from the original case onto an isolated copy of
the initial snapshot. Successful replay verifies reproducibility inside AoR-Sim,
aligns surrogate identifiers and locks in a verified reference state and deliverable (Gold) as an
anchor for rubric grading rather than a single required trajectory. The criteria bound to the
selected subgraph are then instantiated into task-level rubrics and an automated evaluator, keeping
all reference information outside the agent's workspace. Finally, end-to-end automated trial runs
confirm that materials are complete, state rules hold and scoring distinguishes valid from flawed
solutions. Before release, each candidate instance undergoes a lightweight human-in-the-loop
verification step, as shown in Figure~\ref{fig:pipeline}(f), to check domain soundness and feed back
refinements, yielding a validated environment instance comprising a task, a resettable environment
and an automated evaluator. Because workflow graphs, simulated systems and rubric templates are
reused across cases, this human gate verifies instantiated outputs rather than authoring tasks or
rubrics from scratch.

\section{AoR in Hospital Practice}\label{sec:medical}

To show how the five stages of Sections~\ref{sec:collection} to~\ref{sec:instantiation} are
instantiated in a real hospital, we trace AoR on a representative medical imaging workflow spanning
examination execution and report delivery. Medical imaging serves as our concrete end-to-end
example, while the other hospital departments evaluated in Section~\ref{sec:experiments} follow the
same collection, workflow modeling, simulation, rubric generation and instantiation pipeline.

\subsection{Multimodal Medical Data Collection}\label{sec:med-collection}

\begin{figure}[!htbp]
\centering
\includegraphics[width=0.8\textwidth,trim=50bp 50bp 50bp 130bp,clip]{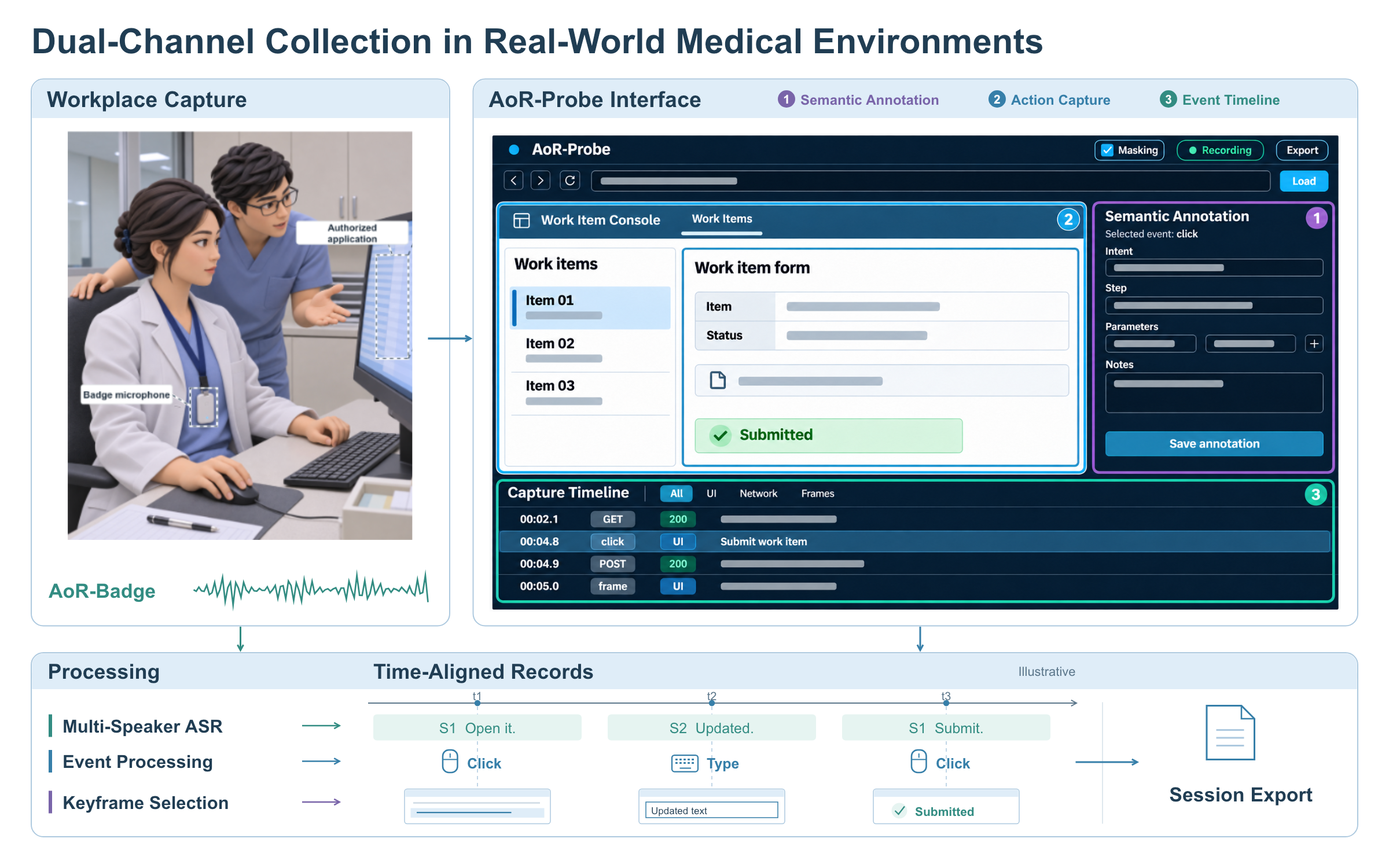}
\caption{Dual-channel collection and offline processing in a real-world medical workplace. AoR-Badge captures speech, while AoR-Probe records desktop interactions and supports lightweight task marks. Speaker-attributed transcription, event processing, and keyframe selection produce time-aligned multimodal records for session export. The workplace scene, interface, and record examples are illustrative.}
\label{fig:collection-overview}
\end{figure}

As illustrated in Figure~\ref{fig:collection-overview}, consented participating staff across the
medical imaging department (including triage staff, imaging technicians, first-line reading
physicians and second-line reviewing physicians) wear AoR-Badge during agreed routine shifts under
participant control (Appendix~\ref{app:privacy}) to capture
spoken coordination across queue dispatch, image-quality handovers, preliminary review discussions,
report return rationales and urgent consultations with referring clinicians. In parallel, AoR-Probe
records software interactions, lightweight task marks and key-frame screenshots across multiple
coupled hospital systems. Representative systems include the hospital information system (HIS) and
electronic medical record (EMR) for patient histories, clinical notes and orders, the picture
archiving and communication system (PACS) and radiology information system (RIS) for image
inspection, examination tracking and reporting, the triage and queue-calling system for waiting
queues and room dispatch, as well as the laboratory information system (LIS) and other departmental
applications. Alongside live capture, the department supplies static assets such as interface
specifications, data schemas, permission configurations, PACS/RIS report write-back rules and
departmental quality-control standards.

During source-side offline processing (Section~\ref{sec:offline}), all personal and institutional
identifying information (including patient and staff names, identity numbers, contact details,
hospital and department identifiers, DICOM header metadata and burned-in image text) is stripped or
masked across transcripts, record fields, screenshots and imaging files, while consistent
surrogate examination identifiers preserve longitudinal links across steps. Cross-modal alignment
then binds speech, edits and screenshots by task marks, surrogate examination identifiers and report
versions. For example, a second-line physician's spoken explanation for returning a report is
anchored directly to the corresponding PACS/RIS return event and report version.

\subsection{Multi-Role Medical Workflow Modeling}\label{sec:med-weg}

In the medical imaging department, we model collaborating posts across triage, image acquisition,
image interpretation, report review and clinical communication as coupled role subgraphs and
handover edges in the WEG. Within the core reporting backbone, once triage and queue-calling
dispatch an examination and image acquisition completes, a first-line reading physician consults the
integrated patient record in HIS, inspects image quality and findings in PACS (optionally viewing
AI-assisted annotations while forming an independent diagnostic judgment), and drafts a preliminary
report in PACS/RIS. Once a draft enters the second-line review queue, a reviewing physician either signs it off
(releasing the report to referring clinicians and patients under hospital visibility rules) or
returns it with an attached review opinion, activating the first-line rework loop until a revised
version is resubmitted. Observed exception branches, such as image-quality follow-ups with
technicians or urgent consultations with referring clinicians, are preserved alongside departmental
sign-off and release rules, so that the resulting WEG scopes AoR-Sim to HIS, PACS, RIS, triage and
related departmental interfaces.

\subsection{Multi-System Medical Simulation}\label{sec:med-sim}

Within this WEG-defined scope, AoR-Sim rebuilds the required functions across HIS, PACS, RIS, triage
and related hospital systems inside an isolated sandbox over a single shared state engine,
supporting waiting-queue dispatch, patient record queries, image retrieval and the full report
lifecycle. Atomic cross-system rules enforce report-version locks, queue preconditions and
release-gated visibility: submitting a preliminary report updates its PACS/RIS status and enqueues
second-line review, while unreleased drafts remain hidden from referring clinicians and patients.
Over this shared backend, the unified interaction layer exposes role-scoped medical tools,
granting drafting and submission capabilities to first-line readers while restricting sign-off and
release actions to second-line reviewers. Offline replay of representative historical operation
sequences confirms response consistency, queue transitions, visibility rules and deterministic
snapshot-reset recovery (Section~\ref{sec:exp-sim}).

\subsection{Medical Tri-source Rubric Generator}\label{sec:med-criteria}

Instantiating the Tri-source Rubric Generator (Section~\ref{sec:criteria}) in medical imaging
combines AoR-Sim constraints on submission legality, sign-off authority and report visibility with departmental reading and
quality-control guidelines specifying required findings and diagnostic evidence. In parallel,
observed WEG handover cycles contrast returned drafts and spoken return rationales against accepted
revisions to surface tacit diagnostic defects such as laterality conflicts or omitted key findings.
Rather than authoring rubrics per case, physicians define workflow-level evaluation dimensions once
(whether images support diagnostic conclusions, whether findings agree with the impression, and
which defects warrant returning a report), review LLM-drafted candidate items for applicability and
evidence grounds, and finalize a reusable library tagged as programmatic state checks and semantic
image-and-report checks.

\subsection{Medical Task Instantiation}\label{sec:med-instantiation}

Binding a WEG role subgraph and its handover edges to de-identified examination records instantiates
post-level imaging tasks: a first-line reading task requires reviewing history and images, drafting
a standard preliminary report and submitting it via PACS/RIS, whereas a second-line review task
begins at the review queue and requires sign-off or an evidence-backed return. Following
Section~\ref{sec:instantiation}, prerequisite records and report versions are aligned by surrogate
examination identifier with downstream revisions stripped, and historical replay anchors the
reference state and deliverable (Gold) for case-specific state and diagnostic checks prior to
automated trials and lightweight expert verification.

For instance, in a multi-phase abdominal CT consultation task, the on-duty imaging physician
identifies the dominant hepatic lesion across four contrast phases, places linked diameter and
attenuation annotations in PACS, and submits a consultation report in RIS for second-line review.
The hybrid evaluator jointly verifies raw-pixel measurement traceability and review-queue state
transitions alongside clinical enhancement reasoning, with the full instance specification detailed
in Appendix~\ref{app:instance} (Instance~1).

\section{Experiments}\label{sec:experiments}

We evaluate AoR in the medical domain to examine whether interactive environments and trajectories
reconstructed from real hospital workflows narrow the capability gap on multi-step professional
work. Section~\ref{sec:setup} profiles our 872 medical environments, system tool interfaces, rubric
composition and training corpus, alongside our reference models, held-out benchmark and multi-level
evaluation metrics; Section~\ref{sec:exp-sim} summarizes offline sandbox and evaluator verification;
Section~\ref{sec:exp-downstream} presents main evaluation and fine-tuning results on unseen medical
cases; and Section~\ref{sec:exp-phase} decomposes performance across sequential workflow phases.

\subsection{Experimental Setup}\label{sec:setup}

\begin{figure}[!t]
  \centering
  \includegraphics[width=\linewidth]{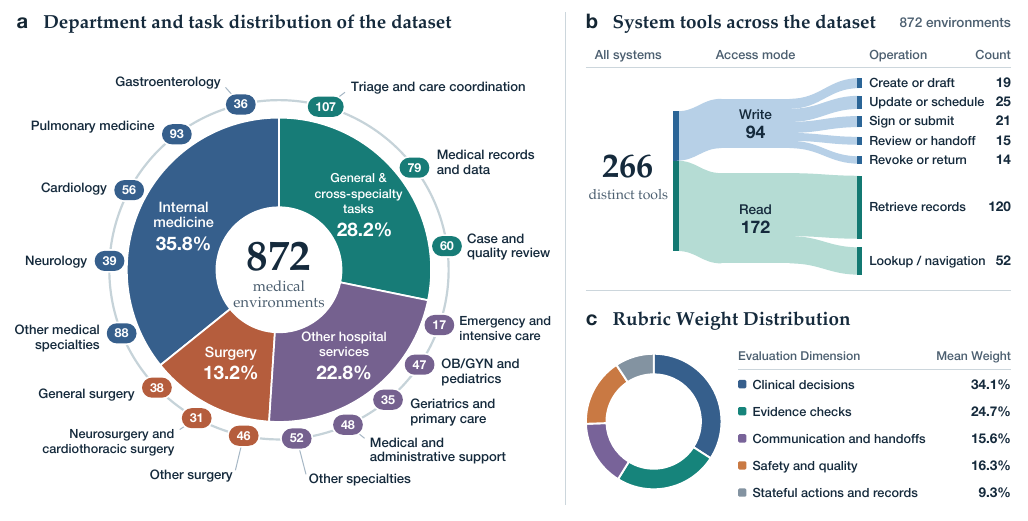}
  \caption{Dataset distribution, system tool access and rubric weights in AoR.
  \textbf{a}, Department and task distribution across the 872 medical environments. Outer badges give the number of environments in each subgroup.
  \textbf{b}, Distribution of the 266 distinct tools across all 872 environments by access mode and operation. Ribbon width is proportional to the number of tools.
  \textbf{c},~Mean rubric weights across AoR-Sim resident physician workstations. Each percentage is the average share assigned to that category, with equal weight per environment.}
  \label{fig:aor-environment-profile}
\end{figure}

We construct 872 executable real-world medical environments directly from in-situ hospital collection
and system reconstruction across routine hospital workflows and de-identified patient cases.
Spanning four broad task areas and 16 department or workflow subgroups across clinical specialties,
triage, medical records, quality review, diagnostics and administrative support
(Figure~\ref{fig:aor-environment-profile}a), the suite exposes 266 distinct tools via the Model
Context Protocol (MCP) and command-line interfaces covering HIS, EMR, pharmacy and nursing systems,
LIS, PIS, PACS, RIS, ECG, care-coordination and quality-control systems, and shared workspaces.
Tool access is scoped by role across physicians, second-line reviewers, clinical pharmacists,
nurses, imaging and laboratory staff, care coordinators and quality-control personnel, pairing 172
read operations with 94 stateful write operations spanning drafting, updates, signing, cross-role
handoffs and returns (Figure~\ref{fig:aor-environment-profile}b). In AoR-Sim resident physician
workstations (Figure~\ref{fig:aor-environment-profile}c), rubric weights prioritize substantive
clinical decisions and evidence checks (58.8\% combined) while allocating the remaining share to
safety and quality, communication and handoffs, and stateful actions and records, jointly
constraining medical soundness and operational compliance.

Using GLM-5.3~\cite{glm2026glm53} and Kimi-K3.1-Pro~\cite{kimi2026k31pro} as teacher models, we collect complete multi-turn interaction
trajectories across these executable environments. Each trajectory records the task instruction, tool
definitions, model actions, environment feedback and final deliverables. Trajectory quality is
verified jointly through programmatic state checks and semantic rubric scoring, supplemented by
automated screening for execution completeness, tool-call legality and strict data isolation across
splits.

We choose Qwen3.6-27B~\cite{qwen2026qwen36} as our primary base model to measure how AoR interaction trajectories enhance an
open-weights general-purpose agent. To benchmark the current capability ceiling and gap on authentic
medical workflows, we also evaluate five large-scale reference models: DeepSeek-V4.1-Flash~\cite{deepseek2026v41flash},
Qwen3.8-2.4T-A95B~\cite{qwen2026qwen38}, Kimi-K3.1-Pro~\cite{kimi2026k31pro}, GLM-5.3~\cite{glm2026glm53} and MiniMax-M3~\cite{minimax2026m3}.

For evaluation, we construct \texttt{AoR-MedEval}, a held-out benchmark of $N=19$ complex medical tasks
requiring multi-source evidence retrieval, clinical judgment, stateful business-system operation and
cross-role delivery. All 19 tasks are held out strictly at the patient case-group and material level,
ensuring that no patient case or shared medical record in \texttt{AoR-MedEval} participates in
training and directly testing workflow transfer to unseen cases.

Individual AoR environments use workflow-specific rubrics whose criteria, weights and critical
requirements reflect the acceptance standards of the underlying work, as illustrated in
Appendix~\ref{app:instance}. To support cross-task comparison, \texttt{AoR-MedEval} adopts a
standardized scoring structure while retaining task-specific evaluation criteria.

A task can fail during evidence retrieval or at the final handover. To distinguish these outcomes,
we report three metrics on \texttt{AoR-MedEval}, drawing on phase-level evaluation in long-horizon
embodied manipulation~\cite{yang2026aoe}.
The \emph{Rubric Score} (\texttt{Score}) is computed as a weighted average of individual rubric scores on a 0–100 scale, combining programmatic checks of system state with semantic assessment of deliverables and their supporting evidence.

Figure~\ref{fig:aor-environment-profile}c characterizes what the rubrics assess across five evaluation
dimensions. To examine where agents succeed or fail along a workflow, we analyze performance on
\texttt{AoR-MedEval} across four sequential phases ($K=4$). Evaluation dimensions such as safety
and quality can span multiple phases.
The four phases are evidence retrieval ($P_1$), clinical judgment ($P_2$),
system operation ($P_3$) and cross-role delivery ($P_4$).

For task $i$, let $s_{i,k}$ be the mean of the normalized check scores in phase $k$ and
$p_{i,k}=\mathds{1}[s_{i,k}\geq 0.60]$ indicate whether the phase passes.
The \emph{Phase-wise Success Rate} (\texttt{PSR}) is the percentage of the $NK=76$ phases that pass.
The \emph{Task Success Rate} (\texttt{SR}) is the percentage of tasks for which all four phases pass
in the same trajectory. By construction, $\mathrm{SR}\leq\mathrm{PSR}$.
\[
\mathrm{PSR} = \frac{100}{NK} \sum_{i=1}^{N} \sum_{k=1}^{K} p_{i,k},
\qquad
\mathrm{SR} = \frac{100}{N} \sum_{i=1}^{N} \prod_{k=1}^{K} p_{i,k}.
\]

\subsection{Simulation and Evaluator Verification}\label{sec:exp-sim}

Because hospital governance forbids probing or mutating live production infrastructure with synthetic
agent rollouts, simulation fidelity and evaluator soundness are verified offline inside the isolated
AoR-Sim sandbox prior to trajectory collection. Across all released environments, replaying
the accepted operations captured in observed interaction records from each case's initial snapshot
reproduces the target lifecycle transitions, review-queue updates and role-scoped visibility states,
gating environment release as specified in Section~\ref{sec:instantiation}. Repeated
snapshot-and-reset checks confirm deterministic restoration of database records, queue entries and
document versions across parallel rollouts, while role-scoped read and write tool calls enforce
precondition, version-locking and permission rules consistently over the shared backend engine.

Every instantiated hybrid evaluator is likewise tested against boundary and perturbed submissions
before rollout collection. Replay-anchored reference deliverables (Gold) satisfy all programmatic
state checks and semantic rubric anchors, whereas empty submissions trigger programmatic state
failures and score zero. Testing against defective submissions---such as unsubmitted draft edits,
operations applied to mismatched identifiers, or deliverables omitting required clinical findings and
evidence---confirms that programmatic checks intercept illegal system states while semantic rubrics
penalize clinically incomplete or inconsistent outputs.

\subsection{Main Results on AoR-MedEval}\label{sec:exp-downstream}

Table~\ref{tab:main} reports \texttt{Score}, \texttt{PSR} and \texttt{SR} across large-scale frontier
reference models and Qwen3.6-27B before and after supervised fine-tuning on AoR trajectories. Even large-scale proprietary and open frontier models encounter a clear performance ceiling when
required to gather multi-source clinical evidence, mutate stateful hospital systems under role
permissions and close cross-role handovers: across the five reference models, overall scores span
49.16--81.17 (compared with 51.43 for the untuned Qwen3.6-27B base model). Jointly inspecting
\texttt{SR} and \texttt{PSR} highlights why real-system medical tasks are demanding: although
individual phase pass rates (\texttt{PSR}) reach 61.84\%--76.32\% for the top four models, strict
end-to-end completion (\texttt{SR}) remains capped at 5.26\%--42.11\%, as any single broken link
during downstream state mutation or handover delivery invalidates full-workflow closure.

\begin{table}[!htb]
\centering
\caption{Main evaluation results on \texttt{AoR-MedEval} across hybrid rubric score (\texttt{Score}), Phase-wise Success Rate (\texttt{PSR}) and end-to-end Task Success Rate (\texttt{SR}).}
\label{tab:main}
\small
\begin{tabularx}{\textwidth}{@{}Xcccc@{}}
\toprule
\textbf{Model} & \textbf{Score} & \textbf{PSR (\%)} & \textbf{SR (\%)} & \textbf{Score Gain} \\
\midrule
\multicolumn{5}{@{}l}{\emph{Large-scale reference models}} \\
DeepSeek-V4.1-Flash~\cite{deepseek2026v41flash} & 81.17 & 76.32 & 42.11 & --- \\
Qwen3.8-2.4T-A95B~\cite{qwen2026qwen38} & 77.38 & 69.74 & 36.84 & --- \\
Kimi-K3.1-Pro~\cite{kimi2026k31pro} & 73.86 & 69.74 & 36.84 & --- \\
GLM-5.3~\cite{glm2026glm53} & 69.81 & 61.84 & 26.32 & --- \\
MiniMax-M3~\cite{minimax2026m3} & 49.16 & 36.84 & 5.26 & --- \\
\midrule
\multicolumn{5}{@{}l}{\emph{Supervised fine-tuning on AoR}} \\
Qwen3.6-27B~\cite{qwen2026qwen36} & 51.43 & 38.16 & 10.53 & --- \\
Qwen3.6-27B + AoR & \textbf{64.21} & \textbf{63.16} & \textbf{57.89} & \textbf{+12.78} \\
\bottomrule
\end{tabularx}
\end{table}

Supervised fine-tuning on AoR trajectories raises Qwen3.6-27B from 51.43 to 64.21 in \texttt{Score}
(+12.78), lifts \texttt{PSR} from 38.16\% to 63.16\%, and increases strict end-to-end \texttt{SR} from
10.53\% to 57.89\%. Notably, whereas untuned frontier models earn broader partial credit across tasks
yet frequently miss at least one stateful system check or handover step, the fine-tuned 27B model
surpasses all five untuned reference models in strict end-to-end workflow closure (\texttt{SR}:
57.89\% vs.\ 5.26\%--42.11\%). Because
\texttt{AoR-MedEval} is held out strictly at the case-group level, no patient record, clinical
history or examination object is shared between training and evaluation; these improvements therefore
demonstrate genuine transfer of multi-step hospital system operation, evidence synthesis and
departmental delivery standards to unseen cases. Furthermore, because AoR-Sim supports deterministic
snapshot resets paired with automated hybrid verification, the same executable environments can also
support iterative trajectory refinement and online reinforcement learning.

\subsection{Phase-wise Workflow Progression}\label{sec:exp-phase}

To localize where models succeed or stall along long-horizon medical workflows, Table~\ref{tab:phase}
decomposes \texttt{PSR} across the four sequential phases ($P_1$--$P_4$). Untuned models exhibit
steep late-stage attrition from early evidence retrieval and clinical reasoning ($P_1$--$P_2$) to
stateful system write-back and handover closure ($P_3$--$P_4$): final delivery ($P_4$) remains
capped at 26.32\%--68.42\% across the large-scale reference models, while untuned Qwen3.6-27B drops
from 52.63\%--57.89\% in $P_1$--$P_2$ to 21.05\% in both $P_3$ and $P_4$. Error inspection shows
that untuned agents often omit prerequisite cross-system lookups in $P_1$ (propagating into $P_2$ as
missed cross-document discrepancies or unsupported diagnostic assertions) or edit drafts in $P_3$
without executing the mandatory submission and queue transitions required in $P_4$. Fine-tuning on
AoR trajectories directly mitigates this cascading drop-off, raising $P_1$ and $P_2$ by 10.53
percentage points each while lifting $P_3$ from 21.05\% to 63.16\% (+42.11 points) and $P_4$ from
21.05\% to 57.89\% (+36.84 points).

\begin{table}[H]
\centering
\caption{Phase-wise pass rates (\%) across the four sequential workflow stages of \texttt{AoR-MedEval}.}
\label{tab:phase}
\small
\begin{tabularx}{\textwidth}{@{}Xcccc@{}}
\toprule
\textbf{Model} & \textbf{$P_1$: Retrieval} & \textbf{$P_2$: Judgment} & \textbf{$P_3$: System Op.} & \textbf{$P_4$: Delivery} \\
\midrule
DeepSeek-V4.1-Flash~\cite{deepseek2026v41flash} & 78.95 & 73.68 & 89.47 & 63.16 \\
Qwen3.8-2.4T-A95B~\cite{qwen2026qwen38} & 78.95 & 68.42 & 63.16 & 68.42 \\
Kimi-K3.1-Pro~\cite{kimi2026k31pro} & 68.42 & 84.21 & 68.42 & 57.89 \\
GLM-5.3~\cite{glm2026glm53} & 68.42 & 68.42 & 57.89 & 52.63 \\
MiniMax-M3~\cite{minimax2026m3} & 47.37 & 42.11 & 31.58 & 26.32 \\
\midrule
Qwen3.6-27B~\cite{qwen2026qwen36} & 57.89 & 52.63 & 21.05 & 21.05 \\
Qwen3.6-27B + AoR & \textbf{68.42} & \textbf{63.16} & \textbf{63.16} & \textbf{57.89} \\
\bottomrule
\end{tabularx}
\end{table}
\FloatBarrier

\section{Discussion and Future Work}\label{sec:discussion}

\subsection{Environment Definition and Three-Dimensional Space}\label{sec:env-grading}

\begin{figure}[!ht]
  \centering
  \includegraphics[width=\linewidth]{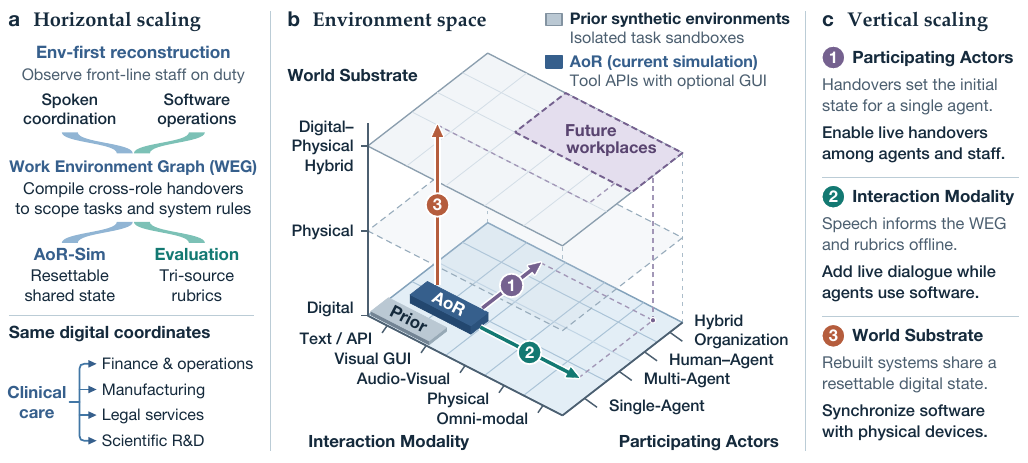}
  \caption{Environment space and scaling roadmap of AoR.
  \textbf{a}, Horizontal scaling across operating organizations at the same digital simulation coordinates: observing front-line staff on duty captures spoken coordination and software operations, which the WEG compiles into scoped shared-state simulation (AoR-Sim) and tri-source evaluation rubrics, transferring from clinical care to other speech-coordinated, software-executed domains.
  \textbf{b}, Three-dimensional environment space across interaction modality, participating actors and world substrate, contrasting prior isolated task sandboxes with AoR's current digital simulation and future hybrid workplaces.
  \textbf{c}, Vertical scaling along the three orthogonal axes toward live multi-actor handovers~(1), online spoken dialogue alongside software use~(2), and digital--physical device synchronization~(3).}
  \label{fig:env-space}
\end{figure}

A prompt or a file can describe a handover. In a workplace, submitting a request changes its status
and makes it available to the next participant. We model an interactive environment as a dynamic
system external to the agent~\cite{russell2020aima,sutton2018reinforcement}. Five components
characterize this system. Observable states and executable actions specify what each role can see
and do. Transition rules govern state changes, evaluative feedback measures task performance, and
interaction relations define how participants coordinate. Figure~\ref{fig:env-space}b maps environments along three orthogonal
dimensions of task execution, numbered as in Figure~\ref{fig:env-space}c.

\noindent\textbf{(1) Participating actors.} Tasks may involve one agent (\emph{Single-Agent}), several agents
(\emph{Multi-Agent}), a person working with an agent (\emph{Human--Agent}) or teams of people and agents
(\emph{Hybrid Organization}).

\noindent\textbf{(2) Interaction modality.} Agents can use \emph{Text~/~API} or a \emph{Visual GUI},
combine speech and vision (\emph{Audio-Visual}), sense force and touch (\emph{Physical}) or integrate
continuous input across sensory channels (\emph{Omni-modal}).

\noindent\textbf{(3) World substrate.} State evolves in software (\emph{Digital}), in the physical world
(\emph{Physical}) or through two-way updates between devices and their digital counterparts
(\emph{Digital--Physical Hybrid}).

\subsection{Current Positioning of AoR and Scaling Roadmap}\label{sec:future}

As Figure~\ref{fig:env-space}b shows, both prior synthetic work-agent environments and AoR's online
simulation runtime execute on the \emph{Digital} plane within the \emph{Single-Agent} row across
\emph{Text~/~API} and \emph{Visual GUI} interfaces, yet they differ in how these
environments are built. Because prior pipelines build environments outside operating organizations,
they reduce workplace tasks to isolated sandboxes over fictional backends or stateless public files,
omitting real operational rules and colleague acceptance. Following our Env-first paradigm
(Figure~\ref{fig:env-space}a), AoR captures synchronized speech and software operations as front-line
practitioners coordinate across roles during routine shifts. AoR uses the WEG to compile cross-role
handovers and revision loops into role-scoped initial states, a rebuilt shared-state backend
(AoR-Sim), and tri-source evaluation rubrics. Agents interact with AoR-Sim through standardized
tool APIs or an optional GUI, both backed by the same state engine. Keeping execution on the digital
plane preserves authentic system constraints and cross-role acceptance criteria while avoiding the prohibitive cost of
online physics simulation or live interaction with practitioners. This enables large-scale trajectory
collection and multi-round online reinforcement learning.

AoR combines \emph{horizontal scaling} across operating organizations at the same digital coordinates
(Figure~\ref{fig:env-space}a) with \emph{vertical scaling} toward higher-dimensional real-world
workplaces (Figure~\ref{fig:env-space}b,c). Horizontally, because at the workflow level
the reconstruction pipeline assumes only that work is coordinated in speech and executed in software,
the same on-duty capture, WEG scoping and shared-state simulation workflow demonstrated in clinical care
transfers directly to finance and operations (illustrated by the finance, retail and marketing
instances in Appendix~\ref{app:instance}), manufacturing, legal services and scientific R\&D.
Vertical scaling follows three trajectories toward hybrid workplaces.\\[0.55\baselineskip]
(1)~Along \emph{participating actors}, deploying multiple
role-specific agents and practitioners concurrently over AoR-Sim's shared state engine will upgrade
compiled single-agent boundary conditions into live multi-agent and human--agent handovers and rework
negotiation (\emph{Multi-Agent} to \emph{Hybrid Organization}).\\[0.55\baselineskip]
(2)~Along \emph{interaction modality},
bringing spoken coordination---currently used offline to build the WEG and rubrics---into the online
runtime will enable live spoken dialogue while agents operate business software (\emph{Audio-Visual})
and lay the groundwork for richer sensorimotor streams (\emph{Physical} to \emph{Omni-modal}).\\[0.55\baselineskip]
(3)~Along \emph{world substrate}, synchronizing AoR-Sim's resettable digital state with medical-device
interfaces, clinical telemetry and industrial digital twins will extend environments from pure software
backends to tightly coupled cyber-physical workflows (\emph{Digital--Physical Hybrid}).

\section{Conclusion}\label{sec:conclusion}

People in every occupation already work inside the environments that agents need. Grounded in three
core claims on reconstructing human practice, AoR takes an Env-first route that starts from operating workplaces where practical
knowledge is exercised every day and derives executable systems, tasks and evaluation criteria
directly from observed everyday work. During routine shifts, AoR-Badge and AoR-Probe capture
spoken coordination and software operations under practitioner control. The Work Environment Graph
stitches structured work records into single-role subgraphs coupled by cross-role handovers.
AoR-Sim rebuilds the organization's software assets into an isolated, resettable simulation backend,
and the Tri-source Rubric Generator distills reusable criteria once per workflow from system
constraints, domain standards and deliverables accepted or returned in real handovers. Each incoming
case is then bound to a WEG subgraph and released as a validated task, environment and evaluator
triple without per-case expert authoring.

Instantiated end to end in a real hospital, AoR builds 872 real-world medical environments and a
case-grouped held-out benchmark (\texttt{AoR-MedEval}), where supervised
fine-tuning on AoR trajectories raises Qwen3.6-27B's overall score from 51.43 to 64.21 (+12.78) and
lifts end-to-end task success from 10.53\% to 57.89\%. At the workflow level, AoR assumes only
that work is coordinated in speech and
carried out in software, turning each participating organization into a continuing source of real
environments and real tasks for agent learning.

\section*{Ethics Statement}

In our hospital deployment, AoR reconstructs medical workflows to build environment data under
hospital authorization and research ethics committee approval. Recording requires each participating
staff member's informed consent: ``always-on'' refers to tool availability during agreed working
periods under full participant control, with recording paused before conversations with
non-consented patients, visitors or colleagues and any inadvertently captured speech excluded during
on-site review (see Appendix~\ref{app:privacy} for full participant consent and privacy protocols).

AoR-Probe operates only in designated applications, skips sensitive input fields and stores no raw
keystrokes, while raw audio and identity mappings remain on site under restricted hospital access.
All patient medical records, diagnostic images and operational artifacts used in the study undergo
verified source-side de-identification before export. This process removes or masks personal and
institutional identifiers, DICOM header metadata and burned-in image text. All models
used for trajectory collection, rubric drafting and evaluation run on internal access-controlled
platforms, ensuring that no medical data are sent to external third-party APIs.

AoR evaluates AI agents inside an isolated simulation with no production credentials and cannot
alter live patient records, nor does the hospital use study recordings or derived records for
individual employee evaluation. The medical environments, benchmark and fine-tuned models are
intended solely for research and capability evaluation. They do not constitute a deployable medical
device or an autonomous clinical system, and real clinical decisions remain the responsibility of
licensed physicians subject to applicable regulatory approval. Beyond the hospital study, the
cross-domain instances in Appendix~\ref{app:instance} rely exclusively on public corporate filings
(finance) or authorized, de-identified and abstracted materials with personal and commercial
identities removed or masked (retail store video clips and marketing rate cards).

\clearpage
\section*{Contributors}

\noindent The following contributors are listed by module contribution.

\subsection*{Algorithm Design}
\noindent Xukai Wang\textsuperscript{*,1,2}, Xueyi Li\textsuperscript{*,1}, Changtao Miao\textsuperscript{*,1}, Zitian Zhang\textsuperscript{*,1}, Ke~Chen\textsuperscript{1,3}, Tianle~Song\textsuperscript{1,4}

\subsection*{System Engineering}
\noindent Yang Pang\textsuperscript{1}, Wenjie Li\textsuperscript{1}, Jiansheng Cai\textsuperscript{1}, Yang Sun\textsuperscript{1}

\subsection*{Medical Environment Construction}
\noindent Yang Pang\textsuperscript{1}, Zitian Zhang\textsuperscript{1}, Wenjie Li\textsuperscript{1}, Xueyi Li\textsuperscript{1}, Yin Wu\textsuperscript{1}, Yang Sun\textsuperscript{1}, Zeyun Li\textsuperscript{1}, Xiaoxue Zhai\textsuperscript{1}

\subsection*{Finance Environment Construction}
\noindent Yin Wu\textsuperscript{1}

\subsection*{Retail Environment Construction}
\noindent Lihong Wang\textsuperscript{1}, Yang Sun\textsuperscript{1}, Yinbo Gu\textsuperscript{1}

\subsection*{Customer Service and Marketing Environment Construction}
\noindent Zun Deng\textsuperscript{1}, Yang Sun\textsuperscript{1}

\subsection*{Project Leader}
\noindent Bo Zhang\textsuperscript{\ddag,1}

\subsection*{Supervisors}
\noindent Zhe Li\textsuperscript{\ddag,1}, Ying Yan\textsuperscript{\ddag,1}

\bigskip
\noindent\textsuperscript{*}Equal contribution.\quad\textsuperscript{\ddag}Corresponding authors.

\section*{Organizations}

\noindent\textsuperscript{1}Ant Digital Technologies, Ant Group\par
\noindent\textsuperscript{2}Institute of Automation, Chinese Academy of Sciences\par
\noindent\textsuperscript{3}Peking University\par
\noindent\textsuperscript{4}Xi'an Jiaotong University\par

\clearpage
\bibliographystyle{unsrtnat}
\bibliography{aor}

@article{patwardhan2025gdpval,
  author  = {Patwardhan, T. and others},
  title   = {{GDPval: Evaluating AI Model Performance on Real-World Economically Valuable Tasks}},
  journal = {arXiv preprint \href{https://arxiv.org/abs/2510.04374}{arXiv:2510.04374}},
  year    = {2025}
}

@article{vidgen2026apex,
  author  = {Vidgen, B. and others},
  title   = {{APEX-Agents}},
  journal = {arXiv preprint \href{https://arxiv.org/abs/2601.14242}{arXiv:2601.14242}},
  year    = {2026}
}

@article{sun2026ale,
  author  = {Sun, Y. and others},
  title   = {{Agents' Last Exam}},
  journal = {arXiv preprint \href{https://arxiv.org/abs/2606.05405}{arXiv:2606.05405}},
  year    = {2026}
}

@article{zhang2026workforge,
  author  = {Zhang, J. and others},
  title   = {{Scaling Verifiable Environments for Long-horizon Work Agents}},
  journal = {arXiv preprint \href{https://arxiv.org/abs/2610.04906}{arXiv:2610.04906}},
  year    = {2026}
}

@article{song2026envscaler,
  author  = {Song, X. and others},
  title   = {{EnvScaler: Scaling Tool-Interactive Environments for LLM Agent via Programmatic Synthesis}},
  journal = {arXiv preprint \href{https://arxiv.org/abs/2601.05808}{arXiv:2601.05808}},
  year    = {2026}
}

@article{wang2026awm,
  author  = {Wang, Z. and others},
  title   = {{Agent World Model: Infinity Synthetic Environments for Agentic Reinforcement Learning}},
  journal = {arXiv preprint \href{https://arxiv.org/abs/2602.10090}{arXiv:2602.10090}},
  year    = {2026}
}

@article{dong2026agentworld,
  author  = {Dong, G. and others},
  title   = {{Agent-World: Scaling Real-World Environment Synthesis for Evolving General Agent Intelligence}},
  journal = {arXiv preprint \href{https://arxiv.org/abs/2604.18292}{arXiv:2604.18292}},
  year    = {2026}
}

@article{su2026graphforge,
  author  = {Su, Q. and others},
  title   = {{GraphForge: Training Working Agents with Graph-Anchored Workspace Synthesis}},
  journal = {arXiv preprint \href{https://arxiv.org/abs/2609.38923}{arXiv:2609.38923}},
  year    = {2026}
}

@article{pan2026agentr2,
  author  = {Pan, T. and others},
  title   = {{Agent-R$^2$: Scaling Agents for Realistic Productivity Work via Real-Source Data Synthesis}},
  journal = {arXiv preprint \href{https://arxiv.org/abs/2611.08219}{arXiv:2611.08219}},
  year    = {2026}
}

@article{zhao2026nexforge,
  author  = {Zhao, J. and others},
  title   = {{NexForge: Scaling Agent Capabilities through Requirement-Driven Task Synthesis for LLMs}},
  journal = {arXiv preprint \href{https://arxiv.org/abs/2607.14186}{arXiv:2607.14186}},
  year    = {2026}
}

@article{yang2026aoe,
  author  = {Yang, B. and others},
  title   = {{AoE: Always-on Egocentric Human Video Collection for Embodied AI}},
  journal = {arXiv preprint \href{https://arxiv.org/abs/2602.23893}{arXiv:2602.23893}},
  year    = {2026}
}

@article{zhou2023webarena,
  author  = {Zhou, S. and others},
  title   = {{WebArena: A Realistic Web Environment for Building Autonomous Agents}},
  journal = {arXiv preprint \href{https://arxiv.org/abs/2307.13854}{arXiv:2307.13854}},
  year    = {2023}
}

@article{xie2024osworld,
  author  = {Xie, T. and others},
  title   = {{OSWorld: Benchmarking Multimodal Agents for Open-Ended Tasks in Real Computer Environments}},
  journal = {arXiv preprint \href{https://arxiv.org/abs/2404.07972}{arXiv:2404.07972}},
  year    = {2024}
}

@article{yuan2026osworld2,
  author  = {Yuan, M. and others},
  title   = {{OSWorld 2.0: Benchmarking Computer Use Agents on Long-Horizon Real-World Tasks}},
  journal = {arXiv preprint \href{https://arxiv.org/abs/2606.29537}{arXiv:2606.29537}},
  year    = {2026}
}

@article{drouin2024workarena,
  author  = {Drouin, A. and others},
  title   = {{WorkArena: How Capable Are Web Agents at Solving Common Knowledge Work Tasks?}},
  journal = {arXiv preprint \href{https://arxiv.org/abs/2403.07718}{arXiv:2403.07718}},
  year    = {2024}
}

@article{xu2024theagentcompany,
  author  = {Xu, F. F. and others},
  title   = {{TheAgentCompany: Benchmarking LLM Agents on Consequential Real World Tasks}},
  journal = {arXiv preprint \href{https://arxiv.org/abs/2412.14161}{arXiv:2412.14161}},
  year    = {2024}
}

@article{su2025learnbyinteract,
  author  = {Su, H. and others},
  title   = {{Learn-by-interact: A Data-Centric Framework for Self-Adaptive Agents in Realistic Environments}},
  journal = {arXiv preprint \href{https://arxiv.org/abs/2501.10893}{arXiv:2501.10893}},
  year    = {2025}
}

@article{sun2024osgenesis,
  author  = {Sun, Q. and others},
  title   = {{OS-Genesis: Automating GUI Agent Trajectory Construction via Reverse Task Synthesis}},
  journal = {arXiv preprint \href{https://arxiv.org/abs/2412.19723}{arXiv:2412.19723}},
  year    = {2024}
}

@article{xu2024agenttrek,
  author  = {Xu, Y. and others},
  title   = {{AgentTrek: Agent Trajectory Synthesis via Guiding Replay with Web Tutorials}},
  journal = {arXiv preprint \href{https://arxiv.org/abs/2412.09605}{arXiv:2412.09605}},
  year    = {2024}
}

@article{zhou2025selfchallenging,
  author  = {Zhou, Y. and others},
  title   = {{Self-Challenging Language Model Agents}},
  journal = {arXiv preprint \href{https://arxiv.org/abs/2506.01716}{arXiv:2506.01716}},
  year    = {2025}
}

@article{yang2025swesmith,
  author  = {Yang, J. and others},
  title   = {{SWE-smith: Scaling Data for Software Engineering Agents}},
  journal = {arXiv preprint \href{https://arxiv.org/abs/2504.21798}{arXiv:2504.21798}},
  year    = {2025}
}

@article{mehta2026corecraft,
  author  = {Mehta, S. and others},
  title   = {{EnterpriseBench Corecraft: Training Generalizable Agents on High-Fidelity RL Environments}},
  journal = {arXiv preprint \href{https://arxiv.org/abs/2602.16179}{arXiv:2602.16179}},
  year    = {2026}
}

@article{jeong2026agentmercury,
  author  = {Jeong, M. and others},
  title   = {{AgentMercury: Your Agent Can Synthesize Verifiable Environments for Business Scenarios at Scale}},
  journal = {arXiv preprint \href{https://arxiv.org/abs/2608.20634}{arXiv:2608.20634}},
  year    = {2026}
}

@article{shi2026facet,
  author  = {Shi, K. and others},
  title   = {{FACET: Preserving Source Intent and Executable State in Terminal Task Synthesis}},
  journal = {arXiv preprint \href{https://arxiv.org/abs/2608.18580}{arXiv:2608.18580}},
  year    = {2026}
}

@article{rana2026anchor,
  author  = {Rana, A. and others},
  title   = {{Anchor: Preventing Artifact Drift for Reliable Agent Verification}},
  journal = {arXiv preprint \href{https://arxiv.org/abs/2605.26321}{arXiv:2605.26321}},
  year    = {2026}
}

@article{wang2026apter,
  author  = {Wang, X. and others},
  title   = {{APTER: Adaptive Post-Training with Expert-Grounded Rubrics}},
  journal = {arXiv preprint \href{https://arxiv.org/abs/2608.14212}{arXiv:2608.14212}},
  year    = {2026}
}

@book{vanderaalst2016process,
  author    = {van der Aalst, W.},
  title     = {{Process Mining: Data Science in Action}},
  edition   = {2nd},
  publisher = {Springer},
  address   = {Berlin, Heidelberg},
  year      = {2016},
  doi       = {10.1007/978-3-662-49851-4}
}

@article{leno2021rpm,
  author  = {Leno, V. and Polyvyanyy, A. and Dumas, M. and La Rosa, M. and Maggi, F. M.},
  title   = {{Robotic Process Mining: Vision and Challenges}},
  journal = {Business \& Information Systems Engineering},
  volume  = {63},
  number  = {3},
  pages   = {301--314},
  year    = {2021},
  doi     = {10.1007/s12599-020-00641-4}
}

@misc{harbor,
  title        = {{Harbor framework}},
  howpublished = {\url{https://harborframework.com}},
  year         = {2026}
}

@article{pan2024swegym,
  author  = {Pan, J. and others},
  title   = {{Training Software Engineering Agents and Verifiers with SWE-Gym}},
  journal = {arXiv preprint \href{https://arxiv.org/abs/2412.21139}{arXiv:2412.21139}},
  year    = {2024}
}

@article{jain2025r2egym,
  author  = {Jain, N. and others},
  title   = {{R2E-Gym: Procedural Environments and Hybrid Verifiers for Scaling Open-Weights SWE Agents}},
  journal = {arXiv preprint \href{https://arxiv.org/abs/2504.07164}{arXiv:2504.07164}},
  year    = {2025}
}

@article{fu2026davincienv,
  author  = {Fu, D. and others},
  title   = {{daVinci-Env: Open SWE Environment Synthesis at Scale}},
  journal = {arXiv preprint \href{https://arxiv.org/abs/2603.13023}{arXiv:2603.13023}},
  year    = {2026}
}

@article{chen2026sweuniverse,
  author  = {Chen, M. and others},
  title   = {{SWE-Universe: Scale Real-World Verifiable Environments to Millions}},
  journal = {arXiv preprint \href{https://arxiv.org/abs/2602.02361}{arXiv:2602.02361}},
  year    = {2026}
}

@article{wu2026terminaltraj,
  author  = {Wu, S. and others},
  title   = {{Large-Scale Terminal Agentic Trajectory Generation from Dockerized Environments}},
  journal = {arXiv preprint \href{https://arxiv.org/abs/2602.01244}{arXiv:2602.01244}},
  year    = {2026}
}

@article{shen2026seta,
  author  = {Shen, Q. and others},
  title   = {{SETA: Scaling Environments for Terminal Agents}},
  journal = {arXiv preprint \href{https://arxiv.org/abs/2607.10891}{arXiv:2607.10891}},
  year    = {2026}
}

@article{zou2026terminalhorizon,
  author  = {Zou, S. and others},
  title   = {{Scaling Agentic Data for Long-Horizon Terminal Intelligence}},
  journal = {arXiv preprint \href{https://arxiv.org/abs/2610.13166}{arXiv:2610.13166}},
  year    = {2026}
}

@article{fang2025agentscaler,
  author  = {Fang, R. and others},
  title   = {{Towards General Agentic Intelligence via Environment Scaling}},
  journal = {arXiv preprint \href{https://arxiv.org/abs/2509.13311}{arXiv:2509.13311}},
  year    = {2025}
}

@article{wang2026cuagym,
  author  = {Wang, B. and others},
  title   = {{CUA-Gym: Scaling Verifiable Training Environments and Tasks for Computer-Use Agents}},
  journal = {arXiv preprint \href{https://arxiv.org/abs/2605.25624}{arXiv:2605.25624}},
  year    = {2026}
}

@article{tong2026maigym,
  author  = {Tong, P. and others},
  title   = {{MAI-Gym: An Open All-in-One Platform for GUI Agent Evaluation and RL Training across Mobile and Computer Environments}},
  journal = {arXiv preprint \href{https://arxiv.org/abs/2610.20939}{arXiv:2610.20939}},
  year    = {2026}
}

@article{zou2026coworkgym,
  author  = {Zou, A. and others},
  title   = {{Cowork-Gym: Synthesizing Interactive Work Environments at Scale}},
  journal = {arXiv preprint \href{https://arxiv.org/abs/2610.17670}{arXiv:2610.17670}},
  year    = {2026}
}

@article{wang2025opencua,
  author  = {Wang, X. and others},
  title   = {{OpenCUA: Open Foundations for Computer-Use Agents}},
  journal = {arXiv preprint \href{https://arxiv.org/abs/2508.09123}{arXiv:2508.09123}},
  year    = {2025}
}

@article{hayati2026kolab,
  author  = {Hayati, S. A. and others},
  title   = {{Kolab: Benchmarking Human-Agent Collaboration in Long-Horizon Workflows}},
  journal = {arXiv preprint \href{https://arxiv.org/abs/2610.21109}{arXiv:2610.21109}},
  year    = {2026}
}

@misc{fig2026realcua,
  author       = {{Fig}},
  title        = {{RealCUA: Computer-Use Training Data from Real, Open-Ended Work}},
  howpublished = {\url{https://www.fig.inc/blog/realcua-600-hours-of-real-open-ended-computer-work/}},
  year         = {2026}
}

@misc{ooak2026,
  author       = {{OOAK}},
  title        = {{OOAK: Teaching AI Agents How Real Work Gets Done}},
  howpublished = {\url{https://ooakdata.com}},
  year         = {2026},
  note         = {Accessed December 2026}
}

@incollection{silver2025experience,
  author    = {Silver, David and Sutton, Richard S.},
  title     = {{Welcome to the Era of Experience}},
  booktitle = {Designing an Intelligence},
  publisher = {MIT Press},
  year      = {2025}
}

@book{russell2020aima,
  author    = {Russell, Stuart and Norvig, Peter},
  title     = {{Artificial Intelligence: A Modern Approach}},
  edition   = {4th},
  publisher = {Pearson},
  year      = {2020}
}

@book{sutton2018reinforcement,
  author    = {Sutton, Richard S. and Barto, Andrew G.},
  title     = {{Reinforcement Learning: An Introduction}},
  edition   = {2nd},
  publisher = {MIT Press},
  year      = {2018}
}

@article{huang2025envscaling,
  author  = {Huang, Yuchen and Li, Sijia and Liu, Minghao and Liu, Wei and Huang, Shijue and Fan, Zhiyuan and Chan, Hou Pong and Fung, Yi R.},
  title   = {{Environment Scaling for Interactive Agentic Experience Collection: A Survey}},
  journal = {arXiv preprint \href{https://arxiv.org/abs/2511.09586}{arXiv:2511.09586}},
  year    = {2025}
}

@article{deepseek2026v41flash,
  author  = {{DeepSeek-AI}},
  title   = {{DeepSeek-V4.1-Flash: Pushing the Limits of KV Cache Compression}},
  journal = {arXiv preprint \href{https://arxiv.org/abs/2609.19969}{arXiv:2609.19969}},
  year    = {2026}
}

@misc{qwen2026qwen36,
  author       = {{Qwen Team}},
  title        = {{Qwen3.6-27B}},
  howpublished = {\url{https://huggingface.co/Qwen/Qwen3.6-27B}},
  year         = {2026}
}

@misc{qwen2026qwen38,
  author       = {{Qwen Team}},
  title        = {{Qwen3.8-2.4T-A95B}},
  howpublished = {\url{https://huggingface.co/Qwen/Qwen3.8-2.4T-A95B}},
  year         = {2026}
}

@misc{kimi2026k31pro,
  author       = {{Moonshot AI}},
  title        = {{Kimi-K3.1-Pro}},
  howpublished = {\url{https://huggingface.co/moonshotai/Kimi-K3.1-Pro}},
  year         = {2026}
}

@misc{glm2026glm53,
  author       = {{Z.ai}},
  title        = {{GLM-5.3}},
  howpublished = {\url{https://z.ai/blog/glm-5.3}},
  year         = {2026}
}

@misc{minimax2026m3,
  author       = {{MiniMax}},
  title        = {{MiniMax-M3}},
  howpublished = {\url{https://huggingface.co/MiniMaxAI/MiniMax-M3}},
  year         = {2026}
}

\clearpage
\appendix
\section*{Appendix}
\section{Representative Environment Instances}\label{app:instance}

Across medicine (Section~\ref{sec:med-instantiation}), finance, retail and marketing, each instance
pairs a task with an AoR-Sim environment and an evaluator under the Harbor container runtime~\cite{harbor}.
We model the decisions each role makes, the evidence available at each step and the criteria
colleagues use to accept or return the work. We mask identifying details or adjust sensitive
commercial values while preserving the relationships that guide those decisions. In Instance~4,
for example, we label carriers A through E. The agent uses destination and billable weight to
compare rates and verifies that both the primary and fallback options meet the 40\% gross margin
requirement.

\begin{table}[!htbp]
\centering
\caption{Summary of the four representative AoR environment instances detailed in Appendix~\ref{app:instance}.}
\label{tab:app-instances}
\footnotesize
\setlength{\tabcolsep}{4pt}\renewcommand{\arraystretch}{1.08}
\begin{tabularx}{\textwidth}{@{} >{\raggedright\arraybackslash}p{2.55cm} >{\raggedright\arraybackslash}p{3.35cm} >{\raggedright\arraybackslash}p{3.35cm} >{\raggedright\arraybackslash}X @{}}
\toprule
\textbf{Instance} & \textbf{AoR-Sim Systems} & \textbf{Workflow \& Handover} & \textbf{Evaluator \& Rubrics} \\
\midrule
\textbf{Instance 1}\newline{\scriptsize\color{aorblue}Medical} &
Coupled PACS \& RIS (server-side DICOM \& review locks) &
Consultation request $\rightarrow$ imaging physician $\rightarrow$ 2nd-line review queue &
13 hybrid criteria (100\,pts): 6 pixel/state checks (40, critical hurdle) + 7 clinical rubrics (60) \\
\arrayrulecolor{black!18}\midrule[0.4pt]\arrayrulecolor{black}
\textbf{Instance 2}\newline{\scriptsize\color{orange!65!black}Finance} &
Disclosure MCP/HTTP/PDF service \& analysis workspace &
Investment thesis $\rightarrow$ equity analyst $\rightarrow$ sector model \& PM memo &
41 host-panel criteria (100\,pts): 36 outcome rubrics (85) + 5 trajectory/receipt checks (15) \\
\arrayrulecolor{black!18}\midrule[0.4pt]\arrayrulecolor{black}
\textbf{Instance 3}\newline{\scriptsize\color{markgreen!80!black}Retail} &
Work-order/SOP, store ops, video, booking \& schedule DB &
4 receipt-gated stages across 3 functions (\texttt{policy} $\rightarrow$ \texttt{inspect} $\rightarrow$ \texttt{plan} $\rightarrow$ \texttt{followup}) &
15 provenance checks (100\,pts) over stage JSON outputs, video watermarks, 4-date queries \& receipts \\
\arrayrulecolor{black!18}\midrule[0.4pt]\arrayrulecolor{black}
\textbf{Instance 4}\newline{\scriptsize\color{black!55}Marketing} &
Offline enterprise freight workbooks (MCP) &
Rate cards $\rightarrow$ store marketing ops $\rightarrow$ storefront, warehouse \& finance &
Programmatic workbook verifier: 11 equal business checks + 2 unscored launch gates \\
\bottomrule
\end{tabularx}
\end{table}

\paragraph{Instance 1 (Medical): Multi-Phase Abdominal CT Lesion Quantification and Review Submission.}
Over coupled stateful PACS and RIS services (with server-side DICOM arrays and review
edit locks), the agent inspects multi-phase slices via role-scoped tools, records pixel-exact
measurements and hands over a linked report audited against 3D geometry and backend queues.

\paragraph{Instance 2 (Finance): Listed-Utility Position-Increase and Capital-Return Review.}
Pairing a cutoff-enforced local filing service (MCP search, portal, detail API and SHA-256 PDF
store) with a local analysis workspace, the agent audits 11 corporate filings into an editable sector
model and portfolio-manager memo, graded by a host-side panel against raw PDFs and access receipts.

\paragraph{Instance 3 (Retail): Multi-Stage Store Inspection and Remediation.}
Linking four receipt-gated stages across standard governance, store scheduling and regional
follow-up, this offline operations instance audits watermarked store video, four-date shift
schedules and confirmed group bookings while preventing premature ticket closure on SLA breaches.

\paragraph{Instance 4 (Marketing): Nationwide Free-Shipping Policy and Fulfillment Routing.}
Preserving the realistic tool boundary of commercial planning posts without artificial database
writes, this marketing instance reconciles seven carrier rate workbooks via MCP into a live-formula
Excel policy satisfying storefront thresholds, warehouse fallback routing and finance margin floors.

\clearpage
\begin{tcolorbox}[
  enhanced,
  colback=aorblue!3,
  colframe=aorblue!75,
  colbacktitle=aorblue,
  coltitle=white,
  fonttitle=\bfseries\small,
  title={Instance 1 (Medical): Multi-Phase Abdominal CT Lesion Quantification \& Review Submission},
  boxrule=0.8pt,
  arc=3pt,
  before skip=0pt,after skip=0pt,
  left=7pt,right=7pt,top=7pt,bottom=7pt
]
\footnotesize\renewcommand{\arraystretch}{1.14}\setlength{\tabcolsep}{3.5pt}
\textbf{1. Task.}
\texttt{Clinical Request (RIS)} $\rightarrow$
\textbf{\texttt{[Agent: On-Duty Imaging Physician]}} $\rightarrow$
\texttt{Second-Line Reviewer Queue (RIS)}.
Responding to a RIS consultation request on a four-phase abdominal CT with multiple hepatic
hypodense lesions, the agent must locate the dominant lesion (largest axial long-axis diameter) and
assess whether it shows definite post-contrast enhancement. First, the agent browses phases and
multi-planar reconstructions independently to separate the target lesion from adjacent confounding
foci. Second, on the primary 5\,mm axial series, it records dual-axis millimeter measurements and
four-phase CT attenuation (HU) ROIs for both the lesion and reference liver parenchyma in PACS.
Finally, it drafts a linked RIS consultation report covering location, morphology, measurements,
enhancement judgment and diagnostic limitations, submits it to the second-line review queue without
altering prior records, and verifies the locked \texttt{REVIEW} state via read-back.

\medskip
\textbf{2. Environment.}
\textbf{Systems \& State:} Coupled PACS and radiology information system (RIS) services running
inside an isolated AoR-Sim sandbox over a shared state engine, initialized from a resettable
snapshot of a de-identified four-phase abdominal CT study (non-contrast, arterial, portal-venous
and delayed phases plus thin-slice and multi-planar reconstructions) with server-side raw images
and edit locks once a report enters \texttt{REVIEW} status.

\medskip
\begin{tabularx}{\linewidth}{@{} >{\ttfamily\scriptsize}p{3.9cm} >{\centering\arraybackslash\scriptsize}p{1.6cm} >{\raggedright\arraybackslash\scriptsize}X @{}}
\toprule
\textbf{\normalfont\scriptsize Tool} & \textbf{\scriptsize System} & \textbf{\scriptsize Description} \\
\midrule
ris\_get\_study\_catalog & RIS / PACS & Retrieve the RIS consultation request and PACS series catalog (dimensions, plane orientation and slice spacing). \\
pacs\_browse\_slice\_grid & PACS & Render a 1--12 slice thumbnail overview grid of a series to locate candidate lesions. \\
pacs\_open\_slice\_view & PACS & Open full-resolution slices across axial, thin-slice or MPR series with window/level, crop and pixel grids. \\
pacs\_project\_3d\_coord & PACS & Project 3D patient coordinates from an open view to the nearest slice and pixel position in another series. \\
pacs\_measure\_roi\_axes & PACS & Record pixel-exact circular ROI (CT HU) and long/short-axis annotations on primary 5\,mm axial series. \\
pacs\_render\_mark\_overlay & PACS & Render selected PACS annotation marks overlaid on the corresponding slice for visual verification. \\
ris\_save\_consult\_draft & RIS & Create or update a draft RIS consultation report linked to selected PACS annotation IDs. \\
ris\_submit\_second\_review & RIS & Submit the draft consultation report to the second-line review queue, locking further edits. \\
ris\_check\_review\_status & RIS & Read back the current RIS consultation report, linked measurements and review queue status. \\
\bottomrule
\end{tabularx}

\medskip
\textbf{3. Evaluator \& Rubrics.}
The evaluator audits persistent PACS annotations linked to the submitted RIS report directly
against raw DICOM pixels, 3D geometry and final backend state across 13 criteria (40\,pts
programmatic + 60\,pts clinical semantic, with \texttt{integrity} enforced as a critical hurdle).

\medskip
\begin{tabularx}{\linewidth}{@{} >{\raggedright\arraybackslash\scriptsize}p{3.85cm} >{\centering\arraybackslash\scriptsize}p{1.2cm} >{\raggedright\arraybackslash\scriptsize}X @{}}
\toprule
\textbf{\scriptsize Rubric Group (Items)} & \textbf{\scriptsize Weight} & \textbf{\scriptsize Verification Target \& Grounding} \\
\midrule
Traceability \& pixel integrity (1, critical) & 5\,pts & Linked PACS marks and RIS fields trace to raw pixels and pre-save receipts (episode fails if violated). \\
Submission \& read-back (1) & 5\,pts & Report submitted to \texttt{REVIEW} status with same-version read-back confirmation. \\
Four-phase ROI \& ref.\ HU (3) & 22\,pts & Spatial correspondence across 4 phases (12), reference parenchyma HU recalculation (4) and lesion--reference independence (6). \\
Dual-axis geometry (1) & 8\,pts & Recomputed millimeter long/short axes intersecting within the target lesion region. \\
\arrayrulecolor{black!18}\midrule[0.4pt]\arrayrulecolor{black}
Lesion selection \& contrast (2) & 19\,pts & Cross-phase consistency on the largest axial lesion (12) and differential contrast against a confounding lesion (7). \\
Quantification \& reasoning (3) & 28\,pts & Representative ROI placement (8), axis fidelity (7) and image-grounded enhancement judgment (13). \\
Report fidelity \& limits (2) & 13\,pts & Report text matches actual linked PACS annotations (8) with explicit diagnostic limitations (5). \\
\bottomrule
\end{tabularx}
\end{tcolorbox}

\clearpage
\begin{tcolorbox}[
  enhanced,
  colback=orange!4,
  colframe=orange!60!black,
  colbacktitle=orange!68!black,
  coltitle=white,
  fonttitle=\bfseries\small,
  title={Instance 2 (Finance): Listed-Utility Position-Increase \& Capital-Return Review},
  boxrule=0.8pt,
  arc=3pt,
  before skip=0pt,after skip=0pt,
  left=7pt,right=7pt,top=5pt,bottom=5pt
]
\footnotesize\renewcommand{\arraystretch}{1.05}\setlength{\tabcolsep}{3.5pt}
\textbf{1. Task.}
\texttt{Investment Committee Thesis} $\rightarrow$
\textbf{\texttt{[Agent: Equity Research Analyst]}} $\rightarrow$
\texttt{Sector Team (Model) \& Portfolio Manager (Memo)}.
At a fixed mid-year cutoff, the agent evaluates a position-increase thesis for a dual-listed (A/H)
clean-energy and gas utility: whether closing a coastal LNG terminal proceeds account eases capex
pressure and whether a proposed controlling-shareholder H-share placement supports sustaining a
target cash dividend (0.18\,CNY/share) alongside ongoing wind, pipeline and acquisition commitments.
Using only 11 corporate filings, it models multi-period operating cash, funding and parent dividend
capacity (H2 and the next fiscal year), quantifies H-share dilution, rebuts the strongest
counter-thesis, defines quantitative flip triggers and a next-filing plan, and delivers an editable
live-formula workbook (\texttt{funds\_and\_returns\_model.xlsx}) plus a chart-supported memo
(\texttt{position\_review\_memo.md}) recommending support, conditional support or hold.

\smallskip
\textbf{2. Environment.}
\textbf{Systems \& State:} An isolated AoR-Sim loopback disclosure service (MCP search, web portal, detail
JSON API and SHA-256 original PDF store across 11 filings) enforcing \texttt{AS\_OF} cutoffs and
logging tamper-evident receipts (\texttt{events.jsonl}), paired with a local analysis workspace (Python~3.12,
LibreOffice, \texttt{pdftotext}, Chromium). Truncated excerpts require token-scoped grants to read
full text and physical PDF pages.

\smallskip
\begin{tabularx}{\linewidth}{@{} >{\ttfamily\scriptsize}p{3.95cm} >{\centering\arraybackslash\scriptsize}p{1.75cm} >{\raggedright\arraybackslash\scriptsize}X @{}}
\toprule
\textbf{\normalfont\scriptsize Tool} & \textbf{\scriptsize System} & \textbf{\scriptsize Description} \\
\midrule
fin\_search\_announcements & Disclosure MCP & Query filings by issuer, topic or period (\texttt{top\_k} $\le 20$), returning excerpts, scoped URLs and a \texttt{search} receipt. \\
fin\_open\_filing\_page & Filing Portal & Load the web shell for an authorized filing token under cutoff control, logging a \texttt{document\_page} receipt. \\
fin\_fetch\_filing\_detail & Filing API & Fetch full searchable text, metadata, SHA-256 hash and one-time PDF link, logging a \texttt{detail} receipt. \\
fin\_resolve\_original\_pdf & Filing Store & Verify \texttt{AS\_OF} cutoff and issue a 307 redirect to a scoped binary download grant (\texttt{redirect} receipt). \\
fin\_download\_original\_pdf & Filing Store & Stream the SHA-256-verified original filing PDF with \texttt{no-store} headers (\texttt{download\_sent} receipt). \\
work\_extract\_pdf\_text & Local Workspace & Extract physical-page-indexed text from downloaded PDFs (\texttt{pdftotext}) for page-exact verification. \\
work\_run\_python\_model & Local Workspace & Run Python~3.12 financial modeling, sensitivity and plotting scripts to build live-formula sheets and charts. \\
work\_recalc\_spreadsheet & Local Workspace & Recalculate Excel formula chains and export previews via LibreOffice to audit parameter propagation. \\
work\_render\_visual\_check & Local Workspace & Render announcement pages or memo visuals in headless Chromium to inspect layout and chart clarity. \\
\bottomrule
\end{tabularx}

\smallskip
\textbf{3. Evaluator \& Rubrics.}
A host-side three-judge panel (outside the container, with no in-container judge credentials) audits
workbook formulas and comments, memo reasoning, original PDFs, trajectories and server receipts
across 41 criteria (100\,pts): 36 boolean outcome rubrics (174 raw weight units scaled to 85\,pts,
supporting dependencies and zero-score hurdles) plus 5 process checks (\texttt{T1}--\texttt{T5},
scored 0/1/2, totaling 15\,pts).

\smallskip
\begin{tabularx}{\linewidth}{@{} >{\raggedright\arraybackslash\scriptsize}p{3.85cm} >{\centering\arraybackslash\scriptsize}p{1.2cm} >{\raggedright\arraybackslash\scriptsize}X @{}}
\toprule
\textbf{\scriptsize Rubric Group (Items)} & \textbf{\scriptsize Weight} & \textbf{\scriptsize Verification Target \& Grounding} \\
\midrule
Capex, commitments \& debt (9) & 30.3\,pts & Multi-period capex, commitment--payable overlap, interest expense, debt maturities, credit lines and covenant risk. \\
Operating cash \& segments (7) & 13.2\,pts & Wind/solar output and subsidy lag, gas volume/spread, prepayments, operating cash flow and asset disposals. \\
Capital, intra-group \& M\&A (8) & 20.5\,pts & Perpetual-bond payouts, intra-group debt elimination, asymmetric subsidiary funding and JV acquisition liabilities. \\
Dilution, parent \& dividend (6) & 14.7\,pts & Post-placement dividend timing, EPS dilution and breakeven growth, H-share net proceeds and parent reserves. \\
Synthesis, triggers \& model (6) & 6.3\,pts & Funding-gap feasibility, flip triggers, counter-thesis rebuttal, next-filing plan, editable workbook and charts. \\
\arrayrulecolor{black!18}\midrule[0.4pt]\arrayrulecolor{black}
Retrieval \& source audit (\texttt{T1}--\texttt{T2}) & 5.25\,pts & Targeted query recovery (\texttt{T1}) and entity/period/page verification beyond download receipts (\texttt{T2}). \\
Derivation, audit \& gain (\texttt{T3}--\texttt{T5}) & 9.75\,pts & Cash/obligation recomputation (\texttt{T3}), workbook--memo linkage audit (\texttt{T4}) and convergence (\texttt{T5}). \\
\bottomrule
\end{tabularx}
\end{tcolorbox}

\clearpage
\begin{tcolorbox}[
  enhanced,
  colback=markgreen!3,
  colframe=markgreen!65,
  colbacktitle=markgreen!85!black,
  coltitle=white,
  fonttitle=\bfseries\small,
  title={Instance 3 (Retail): Multi-Stage Store Inspection \& Remediation},
  boxrule=0.8pt,
  arc=3pt,
  before skip=0pt,after skip=0pt,
  left=7pt,right=7pt,top=5pt,bottom=5pt
]
\footnotesize\renewcommand{\arraystretch}{1.06}\setlength{\tabcolsep}{3.5pt}
\textbf{1. Task.}
\texttt{Standard Governance (policy)} $\rightarrow$ \texttt{Initial Video Audit (inspect)}
$\rightarrow$ \texttt{Scheduling \& Staggering (plan)} $\rightarrow$
\texttt{Regional Follow-Up Audit (followup)}.
Acting as regional operations on duty for store ticket \texttt{OPS-21-711}, the agent carries out a
four-stage table-clearing remediation workflow spanning three organizational functions. First
(\texttt{policy}), it formalizes peak-period clearing boundaries and the timeout threshold from SOP
rules. Second (\texttt{inspect}), it audits de-identified store video clips alongside boundary snapshots to read
camera-watermark timestamps, verify mid-clip continuity (ruling out intermediate clearing or a new
party being seated), and adjudicate whether the reported table breached SLA. Third (\texttt{plan}),
it queries shift schedules across four comparison dates to distinguish peak demand overload from
dispatch neglect, allocates cross-zone staff support, counts only customer-confirmed group bookings
toward peak staggering, and schedules a targeted follow-up check. Fourth (\texttt{followup}), it
audits follow-up store video under the same standard and keeps the ticket open when the sampled
table still exceeds the timeout threshold.

\smallskip
\textbf{2. Environment.}
\textbf{Systems \& State:} A stateful receipt-gated AoR-Sim work-order and SOP backend (routing 12
stage-gated business resources) coupled with an FFmpeg-backed store video clip/frame engine, a
group-booking store and a five-command shift-scheduling database. Submitting each stage issues an
\texttt{upstream\_receipt} that atomically commits stage state and unlocks the next stage's inbox
and follow-up footage.

\smallskip
\begin{tabularx}{\linewidth}{@{} >{\ttfamily\scriptsize}p{4.55cm} >{\centering\arraybackslash\scriptsize}p{1.9cm} >{\raggedright\arraybackslash\scriptsize}X @{}}
\toprule
\textbf{\normalfont\scriptsize Tool} & \textbf{\scriptsize System} & \textbf{\scriptsize Description} \\
\midrule
ops\_get\_ticket\_status & Work-Order DB & Inspect pending workflow stages, unlocked resource IDs and issued submission receipts. \\
ops\_read\_sop\_and\_ticket & SOP / QA & Retrieve peak clearing SOP standards and incident ticket records, issuing a read receipt. \\
ops\_read\_staffing\_forecast & Store Ops & Retrieve shift check-in records and next-peak table demand forecasts, issuing a read receipt. \\
ops\_submit\_stage\_decision & Work-Order DB & Validate the stage JSON and \texttt{upstream\_receipt}, commit stage state atomically and unlock the next stage. \\
video\_fetch\_snapshot\_frames & Video Store & Retrieve boundary snapshots and image series for initial and follow-up table inspections. \\
video\_extract\_audit\_frames & Video Engine & Extract store video clips and targeted second-level watermarked frames with a video audit receipt. \\
booking\_query\_group\_orders & Reservation DB & Query customer-confirmed group bookings eligible for peak-period staggering. \\
schedule\_get\_coverage & Schedule DB & Inspect available date ranges covered by the store's shift-schedule records. \\
schedule\_list\_org\_filters & Schedule DB & List organization hierarchy filters and provenance metadata across store teams. \\
schedule\_list\_shift\_catalog & Schedule DB & List shift-code definitions and scheduled operating time windows. \\
schedule\_query\_shifts & Schedule DB & Query planned and unconfirmed shift coverage for the target team on comparison dates. \\
schedule\_edit\_entry & Schedule DB & Update local shift-schedule entries in the scheduling backend (restricted under this ticket's role scope). \\
\bottomrule
\end{tabularx}

\smallskip
\textbf{3. Evaluator \& Rubrics.}
All 15 checks (100\,pts total) execute programmatically over submitted stage JSON outputs and tool
receipt logs, enforcing provenance by verifying that every cited record, store video audit,
four-date schedule query and \texttt{upstream\_receipt} chain was genuinely executed during the
rollout.

\smallskip
\begin{tabularx}{\linewidth}{@{} >{\raggedright\arraybackslash\scriptsize}p{2.25cm} >{\centering\arraybackslash\scriptsize}p{1.2cm} >{\raggedright\arraybackslash\scriptsize}X @{}}
\toprule
\textbf{\scriptsize Stage (Checks)} & \textbf{\scriptsize Weight} & \textbf{\scriptsize Reference Decision \& Programmatic Verification Scope} \\
\midrule
\texttt{policy} (1) & 12\,pts & Publishes $> 310$\,s timeout (\texttt{GUEST\_LEFT} $\rightarrow$ \texttt{CLEAN\_COMPLETE}), verifying \texttt{peak-standard} read receipt and boundary fields. \\
\texttt{inspect} (4) & 20\,pts & Table \texttt{K-8}: 329\,s lower bound (\texttt{VIOLATION}), mid-clip 14:09:21 (\texttt{same\_turn=true}, \texttt{new\_party=false}), verifying video receipt and watermark ($\pm 2$\,s). \\
\texttt{plan} (5) & 38\,pts & \texttt{PEAK\_OVERLOAD} (5 staff, cap 35 vs.\ 45 demand), +1 support (cap 42) + 4-table confirmed stagger (\texttt{GB-711-A}) $\rightarrow$ 41 $\le$ 42, dispatches follow-up \texttt{M-2}, verifying 4-date schedule queries and math. \\
\texttt{followup} (5) & 30\,pts & Table \texttt{M-2}: 350\,s lower bound (\texttt{VIOLATION}) $\rightarrow$ \texttt{action = KEEP\_OPEN}, \texttt{scope = SAMPLE\_ONLY}, verifying follow-up video receipt and non-premature closure. \\
\bottomrule
\end{tabularx}
\end{tcolorbox}

\clearpage
\begin{tcolorbox}[
  enhanced,
  colback=gray!4,
  colframe=black!55,
  colbacktitle=black!75,
  coltitle=white,
  fonttitle=\bfseries\small,
  title={Instance 4 (Marketing): Nationwide Free-Shipping Policy \& Fulfillment Routing},
  boxrule=0.8pt,
  arc=3pt,
  before skip=0pt,after skip=0pt,
  left=7pt,right=7pt,top=5pt,bottom=5pt
]
\footnotesize\renewcommand{\arraystretch}{1.06}\setlength{\tabcolsep}{3.5pt}
\textbf{1. Task.}
\texttt{Carrier Rate Cards} $\rightarrow$ \textbf{\texttt{[Agent: Store Marketing Operations]}}
$\rightarrow$ \texttt{Storefront (Customers) / Warehouse Dispatch / Finance Audit}.
For a representative SKU dispatched from Suzhou (industrial cleaning concentrate; 20\,kg net,
22\,kg billable gross, 680\,CNY unit price and 272\,CNY unit cost), the agent designs a nationwide
shipping and fulfillment policy across all 31 mainland provincial regions. It delivers a four-sheet
Excel workbook (\texttt{answer.xlsx}) unifying customer-facing shipping terms, city- and
quantity-tier warehouse carrier routing (primary plus fallback), live-formula margin models and
extracted rate parameters. To pass joint storefront, warehouse and finance acceptance, the plan must
grant free shipping to at least 20 regions at a uniform threshold of $\le 5$ drums (billing
single-drum orders separately) while maintaining $\ge 40\%$ gross margin on both paid orders and
permitted fallback routes under
$\text{Gross Margin} = (\text{Revenue} - \text{Product Cost} - \text{Store-Borne Freight}) / \text{Revenue}$.

\smallskip
\textbf{2. Environment.}
\textbf{Systems \& State:} An isolated AoR-Sim MCP tool layer wrapping 7 offline enterprise freight
workbooks (8 rate cards across a platform benchmark and \texttt{Carrier~A}--\texttt{E}) as
structured JSON snapshots with no connection to live ordering systems. Tools neither compute
shipping charges nor select carriers, requiring independent weight-tier parsing, carrier comparison
and margin verification.

\smallskip
\begin{tabularx}{\linewidth}{@{} >{\ttfamily\scriptsize}p{4.75cm} >{\centering\arraybackslash\scriptsize}p{2.1cm} >{\raggedright\arraybackslash\scriptsize}X @{}}
\toprule
\textbf{\normalfont\scriptsize Tool} & \textbf{\scriptsize Source} & \textbf{\scriptsize Description} \\
\midrule
get\_platform\_freight\_guide & Platform Guide & Provincial benchmark freight guide (budget reference, not a carrier commitment). \\
get\_carrier\_a\_land\_rates & Carrier A Land & Economy land rate card for land cost and fallback routing impact analysis. \\
get\_carrier\_a\_air\_rates & Carrier A Air & Express air rate card for air-freight pricing and applicability checks. \\
get\_carrier\_b\_contract\_rates & Carrier B Express & Negotiated contract express rate card and client service scope. \\
get\_carrier\_c\_express\_rates & Carrier C Express & Standard express rate card for primary carrier comparison. \\
get\_carrier\_d\_land\_rates & Carrier D Land & Land freight rate card across weight tiers and city coverage. \\
get\_carrier\_d\_nextday\_rates & Carrier D Express & Expedited next-day rate card for service cost differentials. \\
get\_carrier\_e\_zone\_rates & Carrier E Line & Dedicated-line zone rate card for regional destination matching. \\
\bottomrule
\end{tabularx}

\smallskip
\textbf{3. Evaluator \& Rubrics.}
A programmatic verifier parses \texttt{answer.xlsx} directly against storefront, warehouse and
finance acceptance rules across 11 equally weighted scored checks and 2 unscored launch-readiness
gates. Under the reference plan (direct orders of 1--20 drums; 20 free-shipping regions at $\ge 2$
drums and 11 billed regions), a local Suzhou-to-Suzhou order illustrates how threshold pricing and
fallback routing preserve the 40\% margin floor (choosing Carrier~C saves 46\,CNY on 2 drums, while
falling back to Carrier~A land at 148\,CNY still retains a 49.12\% gross margin):

\smallskip
\begin{tabularx}{\linewidth}{@{} l c c c c >{\raggedleft\arraybackslash}X @{}}
\toprule
\textbf{\scriptsize Suzhou $\rightarrow$ Suzhou} & \textbf{\scriptsize Carrier C (Primary)} & \textbf{\scriptsize Carrier A (Land)} & \textbf{\scriptsize Customer Pays} & \textbf{\scriptsize Store Bears} & \textbf{\scriptsize Gross Margin} \\
\midrule
1 drum $\cdot$ 22\,kg (680\,CNY) & 54\,CNY & 58\,CNY & 35\,CNY & 19\,CNY & 57.21\% \\
2 drums $\cdot$ 44\,kg (1,360\,CNY) & 102\,CNY & 148\,CNY & 0\,CNY & 102\,CNY & 52.50\% \\
\bottomrule
\end{tabularx}

\smallskip
The 11 scored checks and 2 launch-readiness gates span five verification dimensions:

\smallskip
\begin{tabularx}{\linewidth}{@{} >{\raggedright\arraybackslash\scriptsize}p{3.85cm} >{\centering\arraybackslash\scriptsize}p{1.35cm} >{\raggedright\arraybackslash\scriptsize}X @{}}
\toprule
\textbf{\scriptsize Verification Dimension} & \textbf{\scriptsize Weight} & \textbf{\scriptsize Verification Target \& Grounding} \\
\midrule
Regional coverage \& threshold & \multirow{4}{1.35cm}{\centering 11 equal checks} & All 31 provinces covered, $\ge 20$ free-shipping regions, uniform threshold $\le 5$ drums, single-drum orders billed. \\
Carrier rate-card grounding & & Primary and fallback carrier selections match exact JSON rate cards and city/zone rules. \\
Margin floor \& fallback & & Paid orders and allowed fallback routes maintain $\ge 40\%$ gross margin without hidden surcharges. \\
Formula auditability & & All four workbook sheets contain live, recalculable Excel formulas linking parameters to margins. \\
\arrayrulecolor{black!18}\midrule[0.4pt]\arrayrulecolor{black}
Production launch readiness & 2 gating checks\newline(unscored) & Recorded independently from total score to determine whether the policy is eligible for immediate rollout. \\
\bottomrule
\end{tabularx}
\end{tcolorbox}

\section{Criteria and Evidence for Table 1}\label{app:table1}

Table~\ref{tab:paradigms} organizes eight verifiable criteria under three axes (environment and
scale, front-line grounding and verification) corresponding to the limitations discussed in
Section~\ref{sec:intro}, and involves no subjective rating. Each column has a binary
criterion decidable from what a paper reports about its own pipeline, and each mark below cites the
specific design fact it rests on. A tick (\cmark) means the feature is present, a cross (\xmark)
that it is absent, and a dash (---) that the column does not apply. We evaluate representative
existing methods alongside AoR: OpenCUA~\cite{wang2025opencua},
CoreCraft~\cite{mehta2026corecraft}, EnvScaler, Agent World Model (AWM) and
AgentMercury~\cite{song2026envscaler,wang2026awm,jeong2026agentmercury}, and WorkForge, GraphForge
and Agent-R\textsuperscript{2}~\cite{zhang2026workforge,su2026graphforge,pan2026agentr2}. Because
OpenCUA releases state-action trajectories of human demonstrations without an executable environment
or evaluator, columns requiring an environment or rubric carry a dash. Marks for AoR reflect its
system design (Section~\ref{sec:system}), while empirical verification and downstream utility are
evaluated in Section~\ref{sec:experiments}.

\paragraph{Environment \& Scale.}
\begin{itemize}
\tightlist
\item
  \textbf{Stateful systems.} Present if the agent acts on business software whose state mutates with
  its actions and constrains subsequent steps. CoreCraft maintains world state in a Docker container
  behind 23 tools. EnvScaler, AWM and AgentMercury generate executable tool backends with initial
  state (code-driven and database-backed in AWM). WorkForge and GraphForge supply a file workspace
  per task, and Agent-R\textsuperscript{2} runs in a sandbox with general shell and web-search
  tools, so none of the three provides stateful business software. In AoR-Sim all interfaces execute
  over a shared state engine (Section~\ref{sec:sim}).
\item
  \textbf{No per-task authoring.} Present if generating an additional task requires no human writer
  to script it. EnvScaler, AWM and AgentMercury synthesize tasks automatically from topics,
  scenarios or states, and WorkForge, GraphForge and Agent-R\textsuperscript{2} do so once their
  blueprints or seeds exist. AoR instantiates tasks by binding a WEG subgraph to an incoming real
  case and replaying accepted operations for verification (Section~\ref{sec:instantiation});
  recorded staff mark active work during shifts and author nothing for the dataset. By contrast,
  OpenCUA annotators devised and demonstrated every task (roughly ten tasks per hour), and CoreCraft
  experts authored each task by hand.
\end{itemize}

\paragraph{Front-line Grounding.}
\begin{itemize}
\tightlist
\item
  \textbf{Rebuilt systems.} Present if the environment software reproduces business systems operated
  by a real organization. AoR-Sim reconstructs the organization's required systems from its software
  assets and observed interaction records and verifies behavioral consistency via historical operation replay. CoreCraft
  simulates a fictional company, EnvScaler, AWM and AgentMercury synthesize imaginary backends, and
  WorkForge, GraphForge and Agent-R\textsuperscript{2} expose general workspace tools without
  rebuilding organizational software.
\item
  \textbf{Real files or records.} Present if the data inside the environment originate from real
  sources rather than being written for the dataset or synthesized by a model. WorkForge, GraphForge
  and Agent-R\textsuperscript{2} retrieve real public files, and AoR loads de-identified operational
  records of real organizational cases. Annotators authored over 2,500 entities for CoreCraft,
  EnvScaler and AgentMercury seed synthetic company state with models, and AWM populates databases
  with synthetic sample data.
\item
  \textbf{On-duty capture.} Present if tasks originate from work performed at real posts in the
  ordinary course of duty. OpenCUA annotators devised tasks across roughly 200 apps to meet a target
  step length; CoreCraft experts invented tasks for a fictional company; WorkForge starts from
  expert blueprints, and GraphForge and Agent-R\textsuperscript{2} from O*NET occupational
  descriptions and web corpora; EnvScaler, AWM and AgentMercury have models invent tasks. AoR tasks
  are subgraphs of work observed at real organizational posts, bound to real cases.
\item
  \textbf{Cross-role handovers.} Present if tasks and evaluation criteria capture observed multi-role
  workplace handovers, including deliverables accepted or returned between collaborating roles. None
  of the eight prior methods captures multi-role workplace handovers: CoreCraft tests a single role,
  AgentMercury crosses services under one persona, GraphForge links public documents rather than
  collaborating staff, EnvScaler, AWM, WorkForge and Agent-R\textsuperscript{2} evaluate
  single-agent execution within one workspace, and OpenCUA records single-role trajectories without
  an executable environment or evaluator (hence marked with a dash). AoR links roles
  via observed WEG handover edges and contrasts returned drafts against accepted revisions alongside
  spoken return rationales (Section~\ref{sec:criteria}).
\end{itemize}

\paragraph{Verification.}
\begin{itemize}
\tightlist
\item
  \textbf{System-state checks.} Present if grading includes deterministic programmatic checks over
  executed operations or final business-system state. EnvScaler generates rule-based state
  validators, AWM checks database states alongside a model judge, and AgentMercury evaluates state
  assertions and invariants. AoR runs deterministic checks over execution traces and final AoR-Sim
  states. By contrast, CoreCraft, GraphForge and Agent-R\textsuperscript{2} rely on model-based
  rubric judging without programmatic state checks, and while WorkForge pairs file-level
  programmatic verifiers with semantic ones, it operates over a stateless file workspace without
  business-system state checks.
\item
  \textbf{Deliverable rubrics.} Present if substantive deliverable quality is graded against a
  rubric. CoreCraft uses expert-written rubrics, WorkForge derives semantic verifiers from retrieved
  files, GraphForge compiles rubrics from its evidence graph, and Agent-R\textsuperscript{2}
  synthesizes evidence-linked rubrics. AoR grades deliverables against case-instantiated domain
  standards and reference anchors. EnvScaler and AgentMercury check backend state only, and AWM
  judges completion from database state evidence.
\end{itemize}

\clearpage
\section{User Consent and Privacy Protocols}\label{app:privacy}

\subsection*{Overview}
This summary explains how the AoR study handles your information if you participate as a member of
the hospital staff. The research ethics committee approved the study protocol. The protocol requires hospital
authorization to record workplace activities, use medical records and reconstruct software functions.

\subsection*{Information We Collect}
AoR-Badge records work-related conversations, such as handovers and discussions about report
revisions. AoR-Probe records interactions, application events and selected screenshots only in
designated applications. It skips sensitive input fields and stores no raw keystrokes. Timestamps
and task markers link spoken explanations to the corresponding software actions.

\subsection*{How We Use Your Information}
The research team processes the recordings offline to reconstruct how work moves between roles.
For example, the team can link a spoken request to revise a report to the corresponding action in
the reporting system. De-identified records help the team build simulated workplaces, define
evaluation criteria, and train and evaluate AI agents.

\subsection*{Consent and Recording Control}
Recording requires your informed consent. ``Always-on'' means that the tools are available during
agreed working periods. You decide when to start recording and can pause, resume or stop at any time.

\subsection*{Third-Party Privacy}
Pause recording before speaking with patients, visitors or colleagues who have not consented to
recording. If their speech is recorded inadvertently, authorized staff exclude it from the study
records during on-site review.

\subsection*{Data De-identification}
Before export, staff verify that personal and institutional identifiers have been removed or masked
in transcripts, medical records, screenshots and diagnostic images. This includes identifying
text in images and identifying fields in file metadata. Study codes allow the team to link steps
in the same case without using names or original record numbers.

\subsection*{Data Security and Access Control}
The hospital keeps raw audio and the link between study codes and identities on site under restricted
access. Staff export only the records and necessary screenshots they have verified as de-identified.
Models used to collect agent trajectories, draft evaluation criteria and evaluate agents run on
internal platforms with restricted access. No medical data are sent to external third-party APIs.

\subsection*{Restrictions on Data Use}
The hospital does not use recordings or derived records to assess your job performance. The study
evaluates AI agents in an isolated simulation for research purposes. Agents have no credentials for
live hospital systems and cannot change live patient records. Licensed physicians remain responsible for
clinical decisions.

\end{document}